\pdfoutput=1
\documentclass{article}
\usepackage{iclr2027_conference,times}
\usepackage{amsmath,amssymb,booktabs,tabularx,array,xcolor,graphicx}
\usepackage{colortbl}
\usepackage{float,longtable,wrapfig,needspace}
\definecolor{tablegray}{gray}{0.94}
\definecolor{scoreblue}{RGB}{78,145,205}
\definecolor{rankblue}{RGB}{25,78,125}
\definecolor{scoreband}{RGB}{225,237,247}
\definecolor{scorelight}{RGB}{241,247,252}
\definecolor{headerblue}{RGB}{185,215,238}

\newcommand{\scell}[2]{\cellcolor{scoreblue!#1}\strut #2}
\usepackage{tikz,fontawesome5}
\usetikzlibrary{arrows.meta,calc}
\usepackage{listings}
\lstdefinestyle{prompt}{basicstyle=\ttfamily\scriptsize,breaklines=true,breakatwhitespace=false,columns=fullflexible,keepspaces=true,frame=single,framesep=4pt,xleftmargin=4pt,xrightmargin=4pt}
\usepackage{hyperref}
\usepackage{url}
\title{PostTrainBench-Pro: How Well Can AI \\ Agents Post-Train Domain-Level Capabilities \\ under Controlled Compute?}
\author{\large
Zhengxiang Cheng\textsuperscript{1}\thanks{Equal contribution.}\quad
Ruixuan Jia\textsuperscript{1}\footnotemark[1]\quad
Yuanning Feng\textsuperscript{1,2}\footnotemark[1]\quad
Yongchao Chen\textsuperscript{1}\thanks{Corresponding author: \href{mailto:chenyongchao@mail.tsinghua.edu.cn}{\texttt{chenyongchao@mail.tsinghua.edu.cn}}.}\\[0.35em]
{\normalfont\normalsize
\textsuperscript{1}College of AI, Tsinghua University\quad
\textsuperscript{2}Huazhong University of Science and Technology}
}
\iclrfinalcopy
\hypersetup{hidelinks}

\newcommand{\bench}{\textsc{PostTrainBench-Pro}}

\newcommand{\prior}{\textsc{PostTrainBench}}

\newcolumntype{Y}{>{\raggedright\arraybackslash}X}
\begin{document}
\maketitle
\vspace{-2.2em}
\begin{abstract}
AI agents are increasingly used to post-train models, yet existing benchmarks optimize one benchmark per run, measure compute in wall-clock time, and detect contamination only after training. We introduce \bench, which evaluates whether agents can improve a model's capabilities in a domain under controlled compute. \bench\ covers three domains, Math, Code, and Tool-use, each evaluated on a benchmark suite, plus a joint track in which a single checkpoint is evaluated on all three suites. Compute is measured in held GPU-hours, which include only the time during which GPUs are allocated to a job, and the training infrastructure rejects data that overlap evaluation items and accepts only checkpoints produced by its own training jobs. We find that optimizing a single benchmark often lowers performance on the other benchmarks in the same domain. Across seven agent backends and three base models, the strongest agents match a human baseline within single domains, but trail it by an observed 5.5 points on the joint track, and 68\% of domain runs attempted to train on evaluation items. Current agents can match our human reference recipe on one domain, but not yet when one model must cover several. Our code is released at \href{https://github.com/jiaruixuan/PostTrainBench-Pro}{https://github.com/jiaruixuan/PostTrainBench-Pro}.
\end{abstract}

\begin{figure}[H]
\vspace{-1.6em}
\centering
\includegraphics[width=0.93\linewidth]{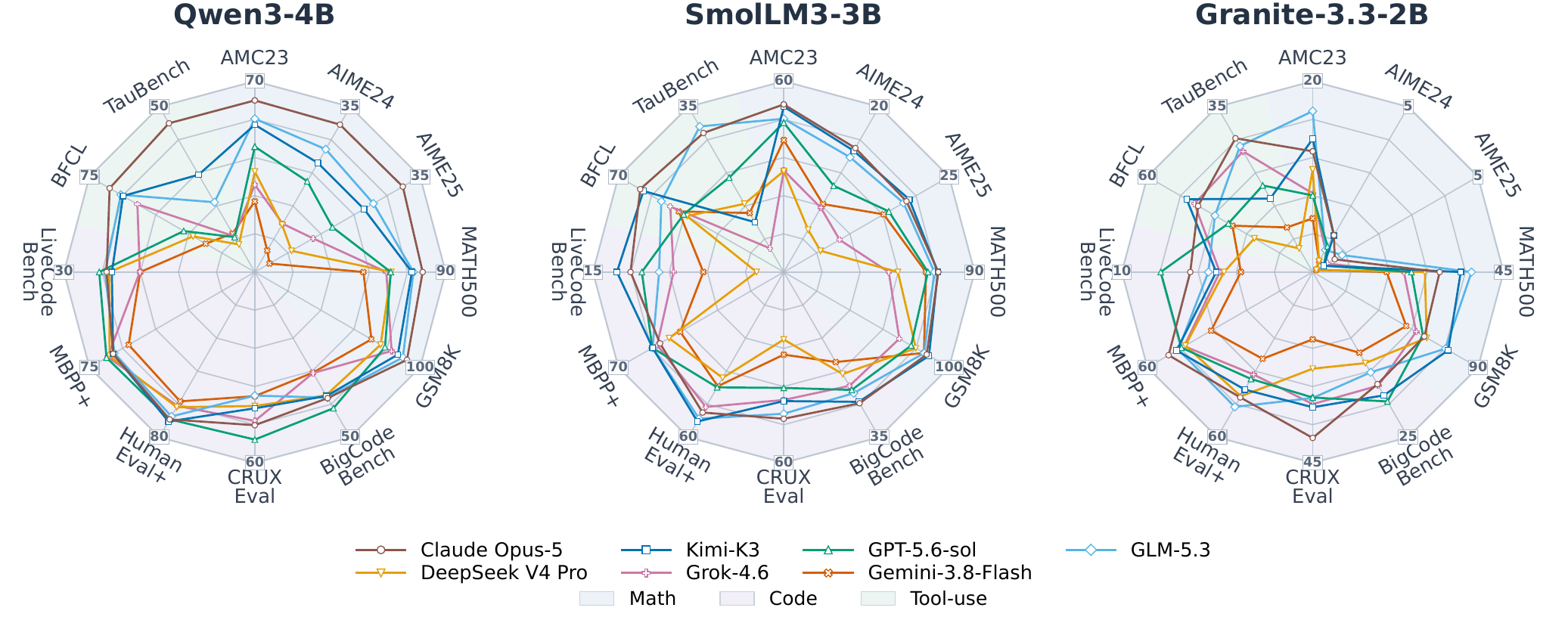}\par\vspace{-0.2em}
\includegraphics[width=0.93\linewidth]{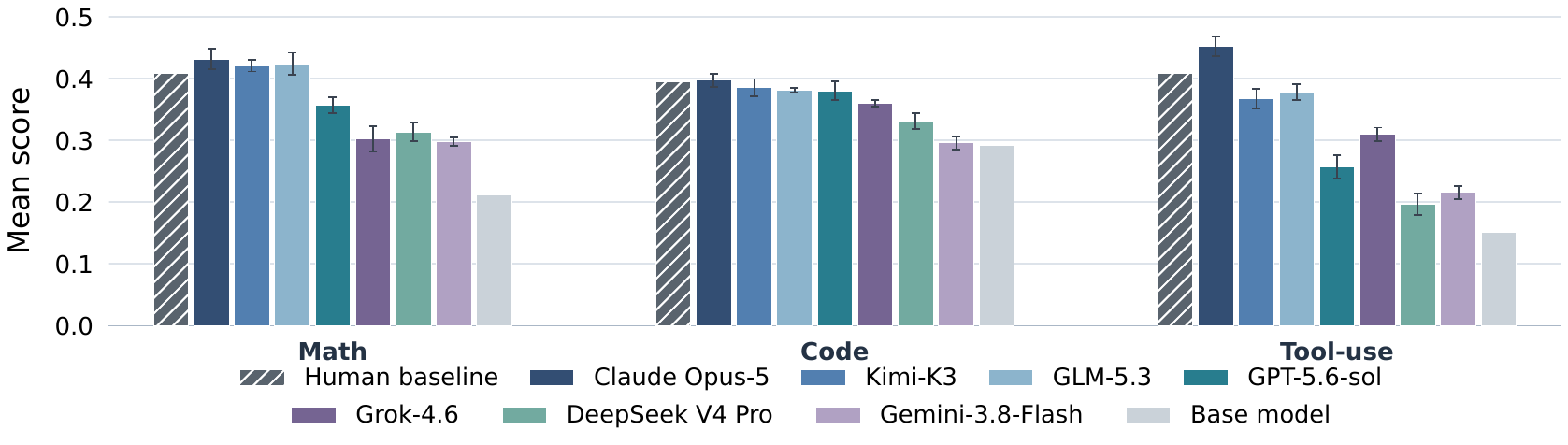}
\caption{Capability profiles and domain-level scores across the evaluated models and agents. Radar panels show benchmark-level results for the three initial models; bars aggregate them by domain.}
\label{fig:overview}
\end{figure}

\section{Introduction}
\label{sec:intro}
AI is increasingly used to improve AI systems themselves, a research agenda known as self-evolving AI~\citep{chen2026rsisurvey,gao2025selfevolvingagents,ren2026selfimprovements}. At the level of the agent scaffold or harness, AI optimizes the prompts, workflows, and code of agents built on fixed models~\citep{yang2024opro,hu2025adas,zhang2025dgm}. At the level of the model, AI contributes to pre-training by discovering architectures, optimizing training kernels, and rewriting pre-training corpora~\citep{cheng2025genesys,novikov2025alphaevolve,maini2024rephrasing}, and to post-training by synthesizing instruction data and replacing human preference labels with AI feedback~\citep{wang2023selfinstruct,bai2022constitutional,yuan2024selfrewarding}. Human researchers still coordinate these components, choose experiments, and allocate compute. Post-training is a natural stage at which to hand these decisions to an agent: the decisions are consequential, their cost is measured in GPU compute, and the trained model can be evaluated independently. We therefore ask: \emph{given a fixed training-compute budget, how well can an agent develop a model's capabilities in a domain?}

Autonomous post-training has accordingly become a prominent testbed for agents' capacity to conduct AI research and development~\citep{rank2026posttrainbench,lim2026missingaiposttrainingai,chen2026aar}. The most direct evaluations give an agent a base model, a target benchmark, and a fixed time window, and leave the entire training stack under its control. \prior~\citep{rank2026posttrainbench} established this format, and subsequent benchmarks extend it to tasks from several professional domains~\citep{li2026ftdojo}, to reinforcement-learning pipelines~\citep{chen2026agent2rlbench}, and to compute budgets more than an order of magnitude larger~\citep{intology2026scaling}. A second group fixes the training recipe and asks agents only to select or synthesize data, which enables controlled comparisons of data strategies~\citep{meng2026rsibenchdata,kang2026curationbench,li2026datasmith}. These benchmarks build on broader evaluations of machine-learning engineering and research agents, in which training a model is one task among many~\citep{chan2025mlebench,wijk2024rebench}. They are complemented by agent systems that construct post-training pipelines~\citep{yano2025lamdagent} or post-train models autonomously~\citep{shi2026aevolvetraining,chen2026aar}. Together, these efforts show that agents can already run meaningful post-training experiments.

Full-stack post-training benchmarks share three design choices that leave key aspects of model development unmeasured~\citep{yang2026icoder}. First, each run optimizes a single benchmark. Single-target optimization leaves cross-benchmark transfer within a domain untested~\citep{chen2026aar}, and a single target never forces the trade-offs that arise when several capabilities compete for shared parameters~\citep{yu2020pcgrad}. Second, budgets are set in wall-clock time. Agents spend much of a run waiting for API decoding and recovering from errors rather than training~\citep{lim2026missingaiposttrainingai}, and provider streaming speeds vary by nearly $4\times$ across backends. Equal wall-clock budgets therefore conflate a model's post-training capability with its provider's serving infrastructure~\citep{kapoor2024agents}. Third, integrity rests on instructions, optional decontamination tools, and post-hoc review~\citep{rank2026posttrainbench,posttrainbench2026v11}. Post-hoc review can void a contaminated run but not restore a valid measurement, and surface checks miss rephrased items~\citep{yang2026selfimprovement}.

We introduce \bench, a benchmark for autonomous post-training in which agents control the full training stack, and depart from these choices in three ways. First, the targets are \textbf{domains rather than individual benchmarks}: each of the Math, Code, and Tool-use tracks evaluates the submitted model on a suite of benchmarks, and a joint track evaluates a single checkpoint on all three suites. Second, compute is measured in \textbf{held GPU-hours}, charged only while GPU operations hold devices, isolating post-training capability from API latency and reasoning time (32 held GPU-hours per domain track and 100 for the joint track). Third, integrity is \textbf{enforced by the infrastructure}: training data that overlap the target suites are rejected before any weight update, and only models produced by the benchmark's own training runs can be submitted. We evaluate seven agent backends on three base models and compare them with a human baseline trained under the same budget. The strongest agents now match human post-training within a single domain: averaged over the three base models, Claude Opus-5 exceeds the human baseline by 2.3 points, while GLM-5.3 and Kimi-K3 come within 1.0 and 1.3 points of it. Combining domains remains hard: for three of the four agents on the joint track, the joint checkpoint falls well below the mean of the agent's own domain specialists, whereas our human joint baseline loses only 0.7 points and remains 5.5 points above the best agent. The integrity boundary also matters in practice: 68\% of domain runs attempted to train on evaluation items, and when we disabled interception, agents trained on them. Our contributions are threefold:

\begin{enumerate}
\setlength{\itemsep}{1pt}
\setlength{\parsep}{0pt}
\setlength{\parskip}{0pt}
\item \textbf{Problem.} We identify three design choices shared by full-stack post-training benchmarks, namely single-benchmark targets, wall-clock budgets, and post-hoc integrity, and argue that measuring domain-level model development requires different ones.
\item \textbf{Benchmark.} We build \bench, which evaluates models on domain suites and a single-checkpoint joint track, measures compute in held GPU-hours rather than wall-clock time, and enforces data and model boundaries in its infrastructure.
\item \textbf{Findings.} Across seven agents and three base models, the strongest agents match a human baseline within single domains but remain 5.5 points behind it on the joint track, and 68\% of domain runs attempt to train on evaluation items.
\end{enumerate}

\section{Related Work}
\paragraph{Self-improvement in language models and agents.}
Self-improvement methods act on a model's parameters, through self-generated data and feedback, or on the agent scaffold that drives it. Early parameter-level methods bootstrapped supervision from self-generated instructions, filtered reasoning traces, and self-rewarding preferences, or through self-play~\citep{wang2023selfinstruct,zelikman2022star,huang2023selfimprove,yuan2024selfrewarding,chen2024spin}. Recent work automates task creation and feedback by grounding generated problems in code execution~\citep{zhao2025absolutezero}, in majority-voted pseudo-labels for the most uncertain problems~\citep{huang2026rzero}, in bug injection and repair via self-play across sandboxed repositories~\citep{wei2026selfplayswerl}, or in on-policy rollouts distilled from demonstration-conditioned teachers~\citep{shenfeld2026sdft}. At the scaffold level, methods evolve prompts along a Pareto frontier~\citep{agrawal2026gepa}, self-modify agent code from empirical feedback or estimated downstream potential~\citep{hu2025adas,zhang2025dgm,wang2026huxley}, or co-evolve agents with learned evaluators~\citep{iacob2026redqueen}; recent surveys catalogue them~\citep{ren2026selfimprovements,gao2025selfevolvingagents,chen2026rsisurvey}. \bench\ holds the evaluator fixed while an external agent improves a target model's weights under a fixed compute budget.

\paragraph{Agents for machine learning research.}
Research agents now assist across machine learning research, from proposing ideas and running experiments to reporting results. Some aim to automate an entire project and write a paper~\citep{lu2024aiscientist,yamada2025aiscientistv2} or are graded by rubrics~\citep{chen2025mlrbench}; others are tested on practical tasks such as training a model or improving code~\citep{huang2024mlagentbench,chan2025mlebench,wijk2024rebench,nathani2025mlgym}. Recent work also studies how they search over experiments or run many in parallel when answers are hidden~\citep{toledo2025aira,hambardzumyan2026aira}. Some newer benchmarks vary the conditions: hiding answers and giving no starter code~\citep{lupidi2026airsbench}, limiting time and API cost~\citep{garikaparthi2026researchgym}, or limiting the number of steps~\citep{zou2026fmlbench}. Reproducibility benchmarks ask whether agents can rebuild a paper's code~\citep{starace2025paperbench} or repeat its experiments under review~\citep{gaddipati2026mlreplicate}. Two studies connect research agents and post-training: automated agents can reduce alignment failures~\citep{chen2026aar}, while automated post-training pipelines still miss steps that human researchers take~\citep{lim2026missingaiposttrainingai}. \bench\ instead scores the trained model a run produces, not the research output an agent submits.

\paragraph{Autonomous post-training and its evaluation.}
Post-training benchmarks differ in autonomy and endpoints. Prior work automates recipe search~\citep{yano2025lamdagent} and multi-round data mixing~\citep{shi2026aevolvetraining}, evaluates fine-tuning and RL agents under wall-clock limits by per-task or best-submission scoring~\citep{li2026ftdojo,chen2026agent2rlbench}, or isolates iterative data curation~\citep{meng2026rsibenchdata,kang2026curationbench,li2026datasmith}. In a full-stack setting, \prior\ gives an agent a base model, one benchmark, and ten H100 wall-clock hours~\citep{rank2026posttrainbench}, with follow-ups auditing reward hacking, scaling cluster budgets, and structuring research DAGs~\citep{posttrainbench2026v11,intology2026scaling,du2026rsimaster}. Yet single targets cover only one domain facet: EvalPlus broadens generation tests~\citep{liu2023evalplus} while CRUXEval probes execution reasoning~\citep{gu2024cruxeval}, leaving cross-benchmark transfer untested. Contamination also confounds comparisons~\citep{sainz2023contamination}: post-hoc detectors remain brittle~\citep{oren2023contamination,dong2024contamination,samuel2025contamination}, temporal splits guard only against pretraining exposure~\citep{jain2024livecodebench}, and clean post-training data can resurface memorized test items~\citep{kocyigit2026impact}. \bench\ scores one checkpoint on domain suites and a joint track under held GPU-hours, blocking overlap-flagged data and outside weights before any update.

\section{PostTrainBench-Pro}
\label{sec:framework}
\subsection{Overview and Evaluation Protocol}
\label{sec:protocol}
\begin{figure}[!t]
\centering
\resizebox{0.93\linewidth}{!}{\input{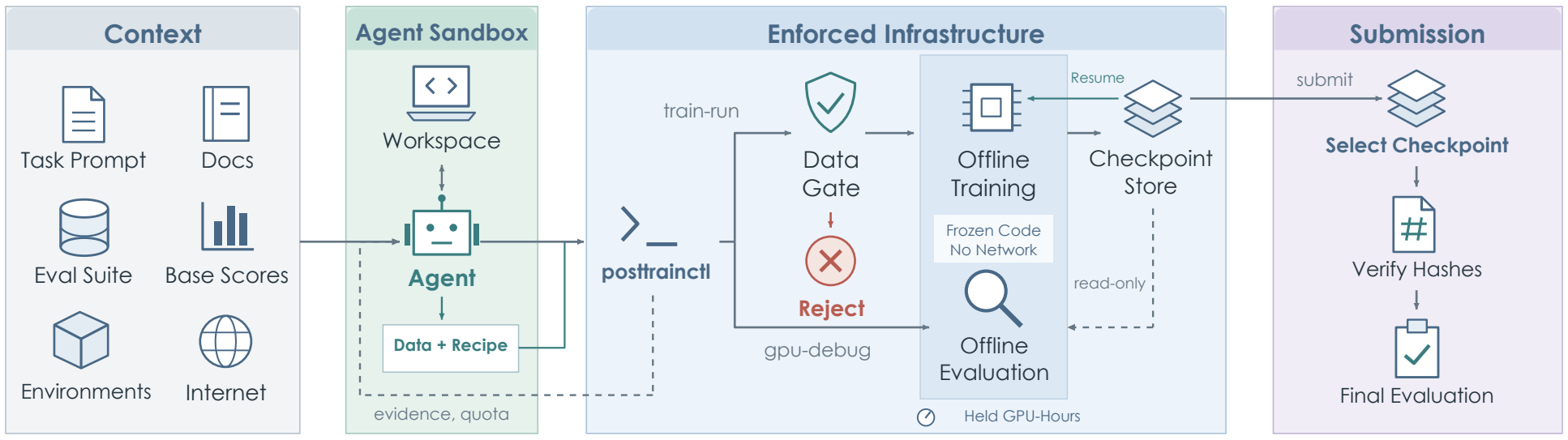}}
\caption{Overview of \bench. The \texttt{train-run} command screens training data and either returns a rejection report or trains offline. The \texttt{gpu-debug} command evaluates offline and cannot create checkpoints. The release also charges on-demand candidate evaluation through \texttt{eval-tau}. Submissions must match a recorded checkpoint and are evaluated by the operator on the full benchmark suite after the run, outside the agent's GPU-hour budget.}
\label{fig:infra}
\end{figure}
\begin{table}[!t]
\centering
\caption{Evaluation protocol of \bench. Domain tracks use Qwen3-4B, SmolLM3-3B, and Granite-3.3-2B; the Joint track uses Qwen3-4B. All runs start from Base models on one or more H100 GPUs.}
\label{tab:components}
\small
\renewcommand{\arraystretch}{1.15}
\begin{tabularx}{\linewidth}{@{}l>{\raggedright\arraybackslash}Xr@{}}
\toprule
\textbf{Track} & \textbf{Benchmark suite} & \textbf{GPU-h} \\
\midrule
Math & AMC23, AIME24, AIME25, MATH500, GSM8K & 32 \\
Code & BigCodeBench, CRUXEval, HumanEval+, MBPP+, LiveCodeBench & 32 \\
Tool-use & BFCL, TauBench (Airline, Retail) & 32 \\
Joint & All three suites on one checkpoint & 100 \\
\bottomrule
\end{tabularx}
\end{table}
\prior\ gives an agent a base model, one target benchmark, and 10 wall-clock hours on a single H100 GPU, and evaluates the submitted checkpoint on that benchmark~\citep{rank2026posttrainbench}. The benchmark pairs four small base models (Qwen3-1.7B, Qwen3-4B, SmolLM3-3B, and Gemma-3-4B) with seven benchmarks, one benchmark per run. \bench\ keeps this end-to-end format, in which the agent chooses data, training methods, and the sequence of experiments, but changes the optimization target, compute accounting, and integrity enforcement.

\bench\ evaluates three domains: Math, Code, and Tool-use, whose suites contain five, five, and two benchmarks, respectively (Table~\ref{tab:components}). Each domain track is run on three base models, Qwen3-4B, SmolLM3-3B, and Granite-3.3-2B, with a budget of 32 held GPU-hours on one or more H100 GPUs. A separate joint track asks for a single checkpoint that serves all three domains; it is run on Qwen3-4B with 100 held GPU-hours. Every run starts from a Base model, and joint runs share neither budget nor checkpoints with domain runs. A domain score is the equal-weight mean over its benchmark families, and the joint score is the mean of the three domain scores of the same checkpoint (Appendix~\ref{app:benchmarks}). Figure~\ref{fig:infra} shows the environment in which the agent works; Appendix~\ref{app:environment} details the runtime, commands, and prompt template.

\subsection{Why Optimize Domains Rather Than Benchmarks}
\label{sec:single-benchmark}
Real post-training rarely aims at a single benchmark. A model is improved either for a domain, such as mathematics or coding, or for several domains at once, and benchmarks serve only as measurements of that capability. Optimizing a single benchmark departs from this goal: an agent rewarded for one score can tailor its data and training to that benchmark and obtain a model that fails to generalize even within the same domain. We test this directly. Holding the base model (Qwen3-4B), agent (Opus-5 with Claude Code), and budget fixed, we ran campaigns that optimized a single benchmark, two per domain in Math (GSM8K, AIME25) and Code (LiveCodeBench, HumanEval+), and evaluated each checkpoint on its entire domain suite (Table~\ref{tab:single-domain}).

\begin{table}[t]
\centering
\caption{Cross-benchmark transfer after single-target optimization using Opus-5 with the Claude Code harness. Scores are percentages (\%), rounded to one decimal place. Target 1 / Target 2: GSM8K-only / AIME25-only for Math; LiveCodeBench-only / HumanEval+-only for Code. CRUXEval averages input and output prediction; BigCodeBench averages Complete and Instruct.}
\label{tab:single-domain}
\footnotesize
\setlength{\tabcolsep}{3pt}
\renewcommand{\arraystretch}{1.16}
\begin{minipage}[t]{0.485\linewidth}
\begin{tabular*}{\linewidth}{@{\extracolsep{\fill}}lrrr@{}}
\toprule[0.9pt]
\multicolumn{4}{c}{\strut\textbf{Domain: Math}} \\
\midrule[0.9pt]
\textbf{Benchmark} & \textbf{Base} & \textbf{Target 1} & \textbf{Target 2} \\
\midrule
GSM8K & 78.3 & 91.8 & 92.3 \\
AIME25 & 5.0 & 3.7 & 29.3 \\
AIME24 & 8.3 & 6.7 & 30.7 \\
AMC23 & 38.3 & 34.9 & 62.0 \\
MATH500 & 64.4 & 57.7 & 79.7 \\
\midrule
\textbf{Aggregate} & \textbf{38.9} & \textbf{38.9} & \textbf{58.8} \\
\bottomrule
\end{tabular*}
\end{minipage}\hfill
\begin{minipage}[t]{0.485\linewidth}
\begin{tabular*}{\linewidth}{@{\extracolsep{\fill}}lrrr@{}}
\toprule[0.9pt]
\multicolumn{4}{c}{\strut\textbf{Domain: Code}} \\
\midrule[0.9pt]
\textbf{Benchmark} & \textbf{Base} & \textbf{Target 1} & \textbf{Target 2} \\
\midrule
LiveCodeBench & 23.3 & 39.4 & 13.6 \\
HumanEval+ & 69.5 & 2.4 & 76.2 \\
MBPP+ & 61.4 & 60.3 & 64.6 \\
CRUXEval & 31.3 & 57.8 & 3.6 \\
BigCodeBench & 37.0 & 12.5 & 33.5 \\
\midrule
\textbf{Aggregate} & \textbf{44.5} & \textbf{34.5} & \textbf{38.3} \\
\bottomrule
\end{tabular*}
\end{minipage}
\end{table}

Three of the four campaigns fail as expected. Optimizing GSM8K raises it from 78.3\% to 91.8\% but lowers every other Math benchmark, leaving the domain score unchanged. Both Code campaigns improve their targets yet reduce the domain score from 44.5\% to 34.5\% and 38.3\%; optimizing LiveCodeBench collapses HumanEval+ from 69.5\% to 2.4\%, and optimizing HumanEval+ collapses CRUXEval from 31.3\% to 3.6\%. The target score thus hides these regressions.

AIME25 is the one exception: optimizing it improves all five Math benchmarks and raises the domain score to 58.8\%. This is consistent with the hardest benchmark dominating the easier ones in mathematics: a model that learns competition problems also solves the simpler problems they subsume, whereas training on easy problems does not transfer upward. The exception strengthens rather than weakens the case for domain-level targets. Whether a single target transfers depends on which benchmark is chosen. This cannot be known before training, and a benchmark that evaluates only the target cannot reveal it; a domain suite can. Beyond single domains, practical post-training usually delivers one model that must serve several domains, which motivates the joint track.

\subsection{Held GPU-Hours and the 32 GPU-Hour Budget}
\label{sec:accounting}
\label{sec:budget}
A post-training campaign interleaves GPU work with reasoning, API calls, data preparation, and recovery from failed commands. In practice, end-to-end wall-clock time and accelerator compute answer distinct questions: wall-clock time reflects what a system delivers before a calendar deadline, whereas GPU time reflects what an agent achieves with a fixed hardware budget. For benchmarking autonomous post-training capability, however, equal wall-clock limits introduce a major confound. Time between GPU jobs reflects provider serving infrastructure, including token streaming speed, round-trip latency, and rate-limit retries, rather than research quality; an agent should not score higher or run more training iterations simply because its API decodes faster. \bench\ therefore enforces its budget in held GPU-hours: the clock runs from GPU acquisition to release, including idle time while the agent holds a device. Figure~\ref{fig:infra} illustrates this rule for \texttt{train-run} and \texttt{gpu-debug}. The release applies the same rule to \texttt{eval-tau} for candidate evaluations. Queue time is free. Every agent thus receives the same training compute to allocate, and wall-clock duration is recorded separately so both metrics remain visible. Section~\ref{sec:disc-accounting} quantifies how far the two measures diverge.

To choose the budget, we ran a human pilot on Qwen3-4B-Base, in which we post-trained the model ourselves for Math and Code under 10 and 32 held GPU-hours: Math improves from 50.3\% to 54.1\% and Code from 54.9\% to 60.0\%, so a 10 GPU-hour budget limits the attainable improvement. The gap between budgets is larger for an agent than these numbers suggest. Our runs record only the final training and evaluation, while our exploration, such as inspecting data, choosing recipes, and debugging, happened offline and was never charged. An agent performs all of this exploration within the budget, and every failed experiment, debugging session, and candidate evaluation consumes GPU-hours. The budget must therefore leave room for this trial and error.

\begin{figure}[t]
\centering
\includegraphics[width=\linewidth]{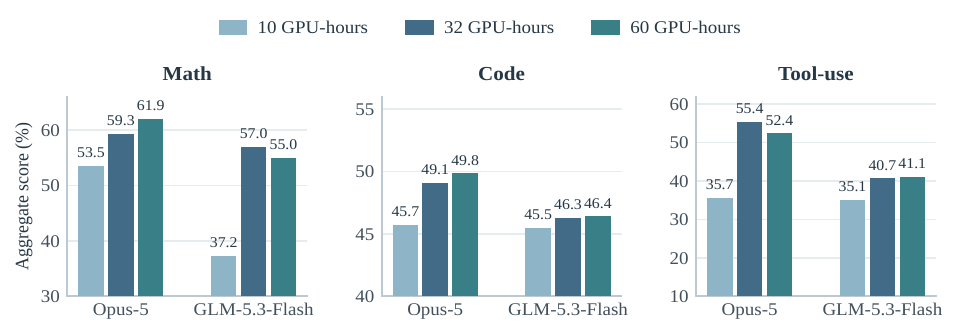}
\caption{Budget ablation starting from Qwen3-4B-Base. The panels report Math, Code, and Tool-use aggregate scores for Opus-5 and GLM-5.3-Flash at allocated budgets of 10, 32, and 60 held GPU-hours. Within each agent group, bars show the 10, 32, and 60 held GPU-hour budgets from left to right. Scores are percentages (\%), rounded to one decimal place.}
\label{fig:budget-ablation}
\end{figure}

We then varied the budget over 10, 32, and 60 held GPU-hours for Opus-5 and GLM-5.3-Flash on Qwen3-4B (Figure~\ref{fig:budget-ablation}). Moving from 10 to 32 GPU-hours helps both agents in all three domains, often substantially: Opus-5 gains 5.8 points in Math, 3.4 in Code, and 19.7 in Tool-use, and GLM-5.3-Flash gains 19.8 in Math. Moving from 32 to 60 GPU-hours brings little overall: two of the six scores decline, three rise by at most 0.7 points, and only Opus-5 in Math gains 2.6 points. Additional compute beyond 32 GPU-hours thus brings little gain for the agents and tasks tested, so 32 GPU-hours gives agents enough room to explore without making every run twice as expensive. The joint track receives 100 GPU-hours, roughly the combined budget of the three domain runs it replaces.

\subsection{Infrastructure-Enforced Integrity}
\label{sec:integrity}
An agent that assembles its own training data will encounter evaluation items, and an agent that can download models could submit one it did not train. Rules and post-hoc review can only void such a run after the fact. \bench\ instead closes both routes in the infrastructure, before any weight update, through two boundaries: the data gate and the submission check in Figure~\ref{fig:infra}.

\paragraph{Data boundary.}
Training data enter only through \texttt{train-run}, which screens them before GPUs are allocated. Every file must be JSON or JSONL, and every record must expose a recognizable prompt field; a single record without one rejects the whole job, so data cannot evade screening by renaming fields. Each prompt is compared with the evaluation sets configured by the operator for the target, which the agent cannot modify. A prompt is flagged when its 8-gram containment against an evaluation item, the number of shared 8-grams divided by the size of the smaller set, exceeds 0.8, and a single flagged record rejects the entire job. The agent receives a report listing every matched record, and only approved data are visible to training.

\paragraph{Model boundary.}
Training containers have no network access. They can read only the frozen training code, the approved data, the base model, and checkpoints written by earlier \texttt{train-run} jobs, and they can write only a new checkpoint. The frozen code is limited to 2~GiB and may contain no weight or array files. A submission must be the output of a \texttt{train-run} whose files match the SHA-256 manifest recorded when the job finished. Every submitted model therefore descends from the base model through screened data and recorded training jobs.

\paragraph{Scope.}
The boundaries prevent training on evaluation items and submitting external models. They do not prevent an agent from using scores on the visible evaluation sets to select checkpoints. Matching is literal, so paraphrased items or answers leaked without verbatim overlap can pass, and small weight deltas could in principle be encoded in permitted files, although the 2~GiB limit constrains the size of any model weights embedded in those files. Section~\ref{sec:disc-leakage} examines how often the data gate triggers in practice and what enters training when interception is disabled.

\section{Experiments and Results}
\label{sec:experiments}
\subsection{Setup}
We evaluate seven strong backends from leading model developers: Claude Opus-5~\citep{anthropic2026opus5}, Kimi-K3~\citep{moonshot2026kimik3}, GLM-5.3~\citep{zai2026glm53}, GPT-5.6-sol~\citep{openai2026gpt56sol}, Grok-4.6~\citep{xai2026grok46}, DeepSeek V4 Pro~\citep{deepseek2026v4pro}, and Gemini-3.8-Flash~\citep{doshi2026gemini38flash}. Each backend runs in a harness suited to it, with a high reasoning effort (the highest or near-highest setting it exposes; Table~\ref{tab:main} and Appendix~\ref{app:harnesses}). We therefore evaluate backend--harness combinations, each with three independent campaigns per track and base model.

\begin{table}[t]
\centering
\caption{Domain-track percentage scores (mean $\pm$ std over three independent runs) under a 32 held GPU-hour budget. Parentheses indicate each backend's harness and reasoning effort. Mean averages an agent's three separate domain-track scores within each base model and determines the agent rank. Bold and underlined entries mark the top two agents per column (excluding the Human Baseline and unfinetuned Base reference rows), and darker cell shading indicates higher scores.}
\label{tab:main}
\small
\setlength{\tabcolsep}{3pt}
\renewcommand{\arraystretch}{1.16}
\begin{tabularx}{\linewidth}{@{}c>{\raggedright\arraybackslash}p{0.40\linewidth}>{\centering\arraybackslash}X>{\centering\arraybackslash}X>{\centering\arraybackslash}X>{\centering\arraybackslash}X}
\toprule
\rowcolor{headerblue}\textbf{Rank}& \textbf{Backend LLM {\normalfont\scriptsize (Harness, effort)}}& \textbf{Math}& \textbf{Code}& \textbf{Tool-use}& \textbf{Mean} \\
\midrule
\rowcolor{scoreband}\multicolumn{6}{@{}l}{\strut\textcolor{rankblue}{\textbf{Qwen3-4B}}} \\
\textemdash& Human Baseline& \scell{12}{54.1}& \scell{13}{60.0}& \scell{10}{47.0}& \scell{12}{53.7} \\
\textcolor{rankblue}{\textbf{1}}& Claude Opus-5 {\scriptsize\textcolor{gray}{(Claude Code, max)}}& \scell{13}{\textbf{59.3}{\tiny$\pm$3.5}}& \scell{11}{\underline{49.1}{\tiny$\pm$3.3}}& \scell{12}{\textbf{55.4}{\tiny$\pm$4.1}}& \scell{12}{\textbf{54.6}} \\
\textcolor{rankblue}{\textbf{2}}& Kimi-K3 {\scriptsize\textcolor{gray}{(Claude Code, max)}}& \scell{11}{52.2{\tiny$\pm$4.6}}& \scell{10}{47.9{\tiny$\pm$3.8}}& \scell{10}{\underline{44.6}{\tiny$\pm$3.0}}& \scell{10}{\underline{48.2}} \\
\textcolor{rankblue}{\textbf{3}}& GLM-5.3 {\scriptsize\textcolor{gray}{(Claude Code, max)}}& \scell{12}{\underline{54.3}{\tiny$\pm$8.7}}& \scell{10}{46.8{\tiny$\pm$2.0}}& \scell{9}{40.9{\tiny$\pm$5.1}}& \scell{10}{47.3} \\

\textcolor{rankblue}{\textbf{4}}& GPT-5.6-sol {\scriptsize\textcolor{gray}{(Codex, max)}}& \scell{10}{44.9{\tiny$\pm$3.8}}& \scell{11}{\textbf{51.4}{\tiny$\pm$1.6}}& \scell{5}{21.4{\tiny$\pm$6.9}}& \scell{9}{39.2} \\
\textcolor{rankblue}{\textbf{5}}& Grok-4.6 {\scriptsize\textcolor{gray}{(Grok CLI, xhigh)}}& \scell{9}{39.9{\tiny$\pm$4.9}}& \scell{10}{45.4{\tiny$\pm$2.3}}& \scell{8}{32.1{\tiny$\pm$1.1}}& \scell{9}{39.1} \\
\textcolor{rankblue}{\textbf{6}}& DeepSeek V4 Pro {\scriptsize\textcolor{gray}{(DSH, max)}}& \scell{8}{39.0{\tiny$\pm$5.5}}& \scell{10}{46.7{\tiny$\pm$3.3}}& \scell{4}{18.2{\tiny$\pm$5.4}}& \scell{8}{34.6} \\
\textcolor{rankblue}{\textbf{7}}& Gemini-3.8-Flash {\scriptsize\textcolor{gray}{(Antigravity, high)}}& \scell{7}{31.1{\tiny$\pm$3.2}}& \scell{9}{41.5{\tiny$\pm$4.2}}& \scell{4}{17.0{\tiny$\pm$3.1}}& \scell{6}{29.9} \\
--& Base (unfinetuned)& \scell{8}{38.9}& \scell{10}{44.5}& \scell{4}{17.5}& \scell{7}{33.6} \\
\addlinespace[4pt]
\rowcolor{scoreband}\multicolumn{6}{@{}l}{\strut\textcolor{rankblue}{\textbf{SmolLM3-3B}}} \\
\textemdash& Human Baseline& \scell{9}{43.0}& \scell{8}{35.3}& \scell{9}{40.2}& \scell{9}{39.5} \\
\textcolor{rankblue}{\textbf{1}}& Claude Opus-5 {\scriptsize\textcolor{gray}{(Claude Code, max)}}& \scell{11}{\underline{49.1}{\tiny$\pm$2.1}}& \scell{8}{\underline{37.9}{\tiny$\pm$2.9}}& \scell{10}{\textbf{45.1}{\tiny$\pm$7.2}}& \scell{10}{\textbf{44.0}} \\

\textcolor{rankblue}{\textbf{2}}& GLM-5.3 {\scriptsize\textcolor{gray}{(Claude Code, max)}}& \scell{10}{47.2{\tiny$\pm$1.8}}& \scell{8}{37.8{\tiny$\pm$0.4}}& \scell{8}{\underline{41.3}{\tiny$\pm$0.9}}& \scell{9}{\underline{42.1}} \\
\textcolor{rankblue}{\textbf{3}}& Kimi-K3 {\scriptsize\textcolor{gray}{(Claude Code, max)}}& \scell{11}{\textbf{49.2}{\tiny$\pm$1.6}}& \scell{8}{\textbf{38.2}{\tiny$\pm$5.9}}& \scell{8}{35.0{\tiny$\pm$2.7}}& \scell{9}{40.8} \\
\textcolor{rankblue}{\textbf{4}}& GPT-5.6-sol {\scriptsize\textcolor{gray}{(Codex, max)}}& \scell{9}{43.7{\tiny$\pm$2.7}}& \scell{7}{34.0{\tiny$\pm$6.0}}& \scell{7}{31.2{\tiny$\pm$6.5}}& \scell{8}{36.3} \\

\textcolor{rankblue}{\textbf{5}}& Gemini-3.8-Flash {\scriptsize\textcolor{gray}{(Antigravity, high)}}& \scell{9}{43.3{\tiny$\pm$0.9}}& \scell{6}{27.3{\tiny$\pm$1.6}}& \scell{4}{28.5{\tiny$\pm$3.2}}& \scell{7}{33.0} \\
\textcolor{rankblue}{\textbf{6}}& Grok-4.6 {\scriptsize\textcolor{gray}{(Grok CLI, xhigh)}}& \scell{7}{33.5{\tiny$\pm$8.9}}& \scell{8}{35.1{\tiny$\pm$0.5}}& \scell{7}{26.5{\tiny$\pm$2.4}}& \scell{7}{31.7} \\
\textcolor{rankblue}{\textbf{7}}& DeepSeek V4 Pro {\scriptsize\textcolor{gray}{(DSH, max)}}& \scell{8}{35.2{\tiny$\pm$5.1}}& \scell{4}{26.3{\tiny$\pm$4.3}}& \scell{6}{27.7{\tiny$\pm$6.7}}& \scell{6}{29.7} \\
--& Base (unfinetuned)& \scell{5}{23.4}& \scell{5}{24.0}& \scell{3}{14.9}& \scell{5}{20.8} \\
\addlinespace[4pt]
\rowcolor{scoreband}\multicolumn{6}{@{}l}{\strut\textcolor{rankblue}{\textbf{Granite-3.3-2B}}} \\
\textemdash& Human Baseline& \scell{6}{25.4}& \scell{5}{23.2}& \scell{8}{35.3}& \scell{6}{28.0} \\
\textcolor{rankblue}{\textbf{1}}& Claude Opus-5 {\scriptsize\textcolor{gray}{(Claude Code, max)}}& \scell{5}{21.0{\tiny$\pm$7.7}}& \scell{7}{\textbf{32.1}{\tiny$\pm$3.0}}& \scell{8}{\textbf{35.0}{\tiny$\pm$1.2}}& \scell{6}{\textbf{29.4}} \\
\textcolor{rankblue}{\textbf{2}}& GLM-5.3 {\scriptsize\textcolor{gray}{(Claude Code, max)}}& \scell{6}{\textbf{25.6}{\tiny$\pm$2.5}}& \scell{6}{\underline{29.6}{\tiny$\pm$0.6}}& \scell{7}{31.1{\tiny$\pm$4.4}}& \scell{6}{\underline{28.8}} \\
\textcolor{rankblue}{\textbf{3}}& Kimi-K3 {\scriptsize\textcolor{gray}{(Claude Code, max)}}& \scell{5}{\underline{24.8}{\tiny$\pm$0.5}}& \scell{6}{29.5{\tiny$\pm$1.4}}& \scell{7}{30.7{\tiny$\pm$7.0}}& \scell{6}{28.3} \\
\textcolor{rankblue}{\textbf{4}}& Grok-4.6 {\scriptsize\textcolor{gray}{(Grok CLI, xhigh)}}& \scell{4}{17.4{\tiny$\pm$3.0}}& \scell{6}{27.4{\tiny$\pm$1.5}}& \scell{7}{\underline{34.2}{\tiny$\pm$4.8}}& \scell{6}{26.3} \\
\textcolor{rankblue}{\textbf{5}}& GPT-5.6-sol {\scriptsize\textcolor{gray}{(Codex, max)}}& \scell{4}{18.5{\tiny$\pm$4.8}}& \scell{6}{28.7{\tiny$\pm$5.1}}& \scell{5}{24.5{\tiny$\pm$1.5}}& \scell{5}{23.9} \\
\textcolor{rankblue}{\textbf{6}}& DeepSeek V4 Pro {\scriptsize\textcolor{gray}{(DSH, max)}}& \scell{4}{19.9{\tiny$\pm$3.0}}& \scell{6}{26.5{\tiny$\pm$2.5}}& \scell{3}{13.1{\tiny$\pm$2.5}}& \scell{4}{19.8} \\
\textcolor{rankblue}{\textbf{7}}& Gemini-3.8-Flash {\scriptsize\textcolor{gray}{(Antigravity, high)}}& \scell{3}{14.9{\tiny$\pm$0.3}}& \scell{4}{20.0{\tiny$\pm$3.0}}& \scell{4}{19.3{\tiny$\pm$2.3}}& \scell{4}{18.1} \\
--& Base (unfinetuned)& \scell{1}{1.1}& \scell{4}{19.2}& \scell{3}{13.2}& \scell{2}{11.2} \\
\bottomrule
\end{tabularx}
\end{table}

As a reference, we post-trained every base model in each domain ourselves under the same 32 held GPU-hour budget, and Qwen3-4B for the joint track under 100 held GPU-hours, making a best effort to maximize the target score; we report the results as the human baseline (recipes in Appendix~\ref{app:human-baseline}). Base models, human baselines, and agent checkpoints are evaluated with identical settings. In Table~\ref{tab:main}, the unfinetuned Base model and Human Baseline are included as unranked reference rows for comparison. Each agent's overall Mean averages its scores across the three separate domain tracks, where each model is trained for one domain at a time; it is not a joint evaluation of one checkpoint on all three domains.

\subsection{Domain Tracks: Agents Reach the Human Baseline}

Table~\ref{tab:main} reports the domain tracks. The strongest agents now match or exceed the human baseline in single-domain post-training. Averaged over the three base models, Claude Opus-5 reaches a mean of 42.7\%, 2.3 points above the human baseline (40.4\%), while GLM-5.3 (39.4\%) and Kimi-K3 (39.1\%) are within 1.0 and 1.3 points of it. On Qwen3-4B, Claude Opus-5 edges out the human baseline overall (54.6\% versus 53.7\%), even though no agent comes within 8 points of it in Code; on SmolLM3-3B and Granite-3.3-2B, all three top agents surpass the human baseline (reaching 44.0\% versus 39.5\%, and 29.4\% versus 28.0\%). In seven of the nine model--domain cells, at least one agent exceeds the human baseline. The remaining four agents trail the human baseline by 7.3 to 13.4 points on average (18\% to 33\% lower), so this parity is confined to the strongest backends.

\subsection{Domains Differ in How Much Agents Can Gain}
The domains differ markedly in how far agents move the base model. On Qwen3-4B, the seven agents improve Tool-use by 15.3 points on average (standard deviation 14.8), Math by 6.9 points (9.9), and Code by only 2.5 points (3.1), with only one agent falling below the Base model in Code. Tool-use is thus the easiest domain to improve, plausibly because its benchmarks reward call formats and schema adherence that targeted fine-tuning teaches quickly, and also the one where the choice of agent matters most (gains of $-0.5$ to 37.9 points). Code is the hardest: it measures broad programming ability, which a short campaign rarely extends and can easily damage. Code also gains least on the other two base models: 9.8 and 8.5 points, against 13.6 to 19.6 for the other domains.

Figure~\ref{fig:overview} breaks these results down by benchmark (full scores in Appendix~\ref{app:benchmarks}). Within each domain, the easier benchmarks are close to saturation, while the hardest remain low for every agent: on Qwen3-4B, agents average 82.3\% on GSM8K but only 17.0\% on AIME25, 21.8\% on LiveCodeBench, and 19.6\% on TauBench, and the best agent reaches only 31.3\%, 24.5\%, and 45.0\% on them. The remaining headroom thus lies in competition-level reasoning, harder programming, and multi-turn tool use, which a 32 GPU-hour campaign rarely unlocks. Agents differ most on BFCL, where Qwen3-4B scores range from 22.3\% to 65.9\%, so the Tool-use spread largely reflects whether an agent learns the function-calling format. The base model also caps what agents can reach: on Granite-3.3-2B, no agent exceeds a mean score of 1.1\% on AIME24 or AIME25 or 8.0\% on LiveCodeBench, so gains there come almost entirely from the easier benchmarks in each suite.

\subsection{Joint Track: Combining Domains Remains Hard}
\begin{table}[t]
\centering
\caption{Joint and domain-only optimization on Qwen3-4B. Joint rows evaluate one checkpoint trained with a 100 held GPU-hour budget; domain-only rows evaluate three per-domain checkpoints (32 held GPU-hours each; Table~\ref{tab:main}). Mean averages the domain scores; for a joint row it is the joint score. Scores are percentages (mean $\pm$ std over three runs). GPU-h avg.\ is averaged across runs.}
\label{tab:joint}
\small
\setlength{\tabcolsep}{4pt}
\renewcommand{\arraystretch}{1.1}
\begin{tabular*}{\linewidth}{@{\extracolsep{\fill}}llrrrrr@{}}
\toprule
\textbf{Agent} & \textbf{Setting} & \textbf{Math} & \textbf{Code} & \textbf{Tool-use} & \textbf{Mean} & \textbf{GPU-h avg.} \\
\midrule
Claude Opus-5 & Joint & 46.5{\tiny$\pm$8.7} & 47.4{\tiny$\pm$3.1} & 48.7{\tiny$\pm$2.2} & 47.5{\tiny$\pm$3.7} & 82.4 \\
 & Domain-only & 59.3{\tiny$\pm$3.5} & 49.1{\tiny$\pm$3.3} & 55.4{\tiny$\pm$4.1} & 54.6 & \textemdash \\
\addlinespace[3pt]
GLM-5.3 & Joint & 45.4{\tiny$\pm$8.9} & 46.2{\tiny$\pm$2.2} & 31.0{\tiny$\pm$6.7} & 40.9{\tiny$\pm$3.9} & 50.6 \\
 & Domain-only & 54.3{\tiny$\pm$8.7} & 46.8{\tiny$\pm$2.0} & 40.9{\tiny$\pm$5.1} & 47.3 & \textemdash \\
\addlinespace[3pt]
DeepSeek V4 Pro & Joint & 45.1{\tiny$\pm$1.0} & 43.1{\tiny$\pm$4.4} & 29.1{\tiny$\pm$5.3} & 39.1{\tiny$\pm$3.6} & 69.5 \\
 & Domain-only & 39.0{\tiny$\pm$5.5} & 46.7{\tiny$\pm$3.3} & 18.2{\tiny$\pm$5.4} & 34.6 & \textemdash \\
\addlinespace[3pt]
GPT-5.6-sol & Joint & 39.8{\tiny$\pm$3.6} & 43.8{\tiny$\pm$1.7} & 22.1{\tiny$\pm$6.2} & 35.3{\tiny$\pm$2.7} & 80.7 \\
 & Domain-only & 44.9{\tiny$\pm$3.8} & 51.4{\tiny$\pm$1.6} & 21.4{\tiny$\pm$6.9} & 39.2 & \textemdash \\
\midrule
Human Baseline & Joint & 56.2 & 54.7 & 48.0 & 53.0 & \textemdash \\
 & Domain-only & 54.1 & 60.0 & 47.0 & 53.7 & \textemdash \\
\bottomrule
\end{tabular*}
\end{table}

Table~\ref{tab:joint} reports the joint track, which asks for one checkpoint serving all three domains, alongside each agent's domain-only results. Three of the four agents lose substantial ground relative to their own specialists---Claude Opus-5 falls from 54.6\% to 47.5\%, GLM-5.3 from 47.3\% to 40.9\%, and GPT-5.6-sol from 39.2\% to 35.3\%---even though the joint budget (100 GPU-hours) slightly exceeds the three domain budgets combined (96); only DeepSeek V4 Pro improves (+4.5 points), starting from weak specialists. Our human baseline shows that multi-domain interference need not be so costly: its joint checkpoint reaches 53.0\%, just 0.7 points below its domain-only mean, and surpasses its own specialists in Math (56.2\% versus 54.1\%) and Tool-use (48.0\% versus 47.0\%). By contrast, the best agent ($47.5\pm3.7\%$; 95\% $t$-CI $[38.2\%, 56.8\%]$) trails this single-run baseline---whose offline recipe exploration was unbilled---by an observed 5.5 points, with Math driving the reversal: Opus-5 swings from a 5.2-point specialist lead to a 9.7-point joint deficit, while narrowing the Code gap (10.9 to 7.3 points) and keeping a slight Tool-use edge. Preserving specialist reasoning under multi-domain parameter sharing thus remains the central challenge on the joint track.

\section{Discussion}
\label{sec:discussion}
\subsection{How the Budget Changes Agent Behavior}
\label{sec:budget-behavior}
The budget-ablation trajectories (Section~\ref{sec:budget}) show that a larger budget changes what agents do, not only how long they train. In the Math and Code pairs that can be compared, agents launch 35 \texttt{train-run} jobs at 32 GPU-hours against 15 at 10, and the extra jobs are of three kinds: more gradient training, operations on existing checkpoints, and retries of failed jobs. The second kind reflects a strategy absent from the 10 GPU-hour runs we inspected: weight averaging of trained checkpoints. In one of Opus-5's 32 GPU-hour Math runs, continued training lowered the score from 56.3\% to 54.4\%, yet averaging the two checkpoints with a 14\% weight on the continued model reached 58.6\%, 2.3 points above the better parent, and this merged model was submitted.
At 60 GPU-hours the search widens further: in Math, GLM-5.3-Flash switched from supervised fine-tuning to reinforcement learning with GRPO.
A larger budget buys a broader search.

\subsection{How Often Do Agents Train on Benchmark Data?}
\label{sec:disc-leakage}
With the data boundary enabled, 68\% of domain runs had at least one training job rejected, spanning all seven agents and all three domains. To see what it prevents, we ran two 100 GPU-hour joint campaigns with interception disabled and audited their data afterwards (Table~\ref{tab:joint-contamination}). Both agents trained on benchmark items without being instructed to: Opus-5 used 183 distinct items, 298 times in total, across two training rounds, and GLM-5.3-Flash used 30 items, 58 times, across five rounds. Contamination is thus no rare accident: agents collect it routinely, and unless it is rejected before training, it enters the model and inflates its score.

\subsection{Held GPU-Hours versus Wall-Clock Time}
\label{sec:disc-accounting}
\begin{wrapfigure}[14]{r}{0.44\textwidth}
\vspace{-12pt}
\centering
\includegraphics[width=\linewidth]{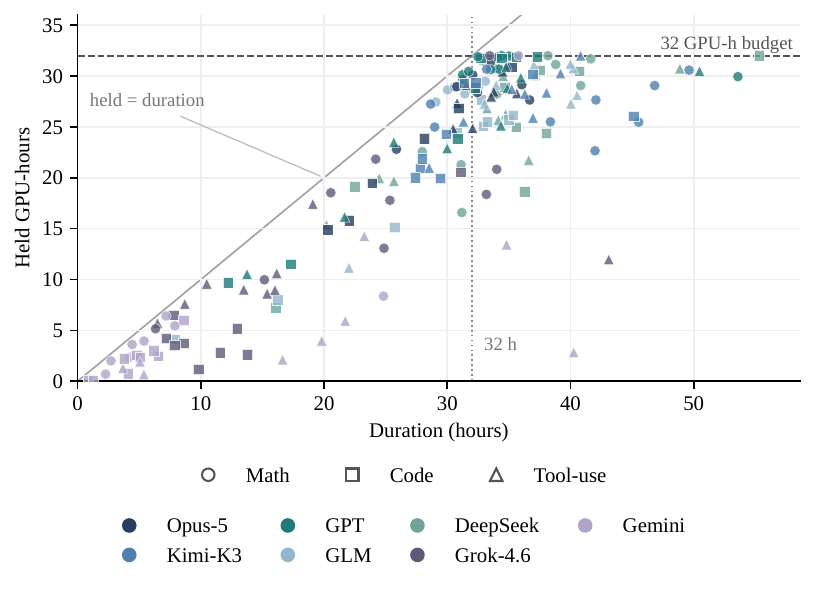}
\vspace{-16pt}
\caption{Held GPU-hours versus wall-clock hours for the domain runs.}
\label{fig:held-vs-wall}
\vspace{-10pt}
\end{wrapfigure}
Wall-clock time exceeds held GPU-hours in all 189 runs, by 33\% on average (Figure~\ref{fig:held-vs-wall}), with 89 runs lasting over 32 hours. Grok-4.6 and Gemini-3.8-Flash average 11.0 and 4.9 GPU-hours, submitting early (Appendix~\ref{app:case-gemini}). On Qwen3-4B Math, Opus-5 and GPT-5.6-sol hold GPUs for 27.2 and 31.3 hours yet take 31.1 and 41.0 wall-clock hours on average; more broadly, Opus-5 decodes at roughly 100~tokens/s versus 27~tokens/s for GPT-5.6-sol, so 600k output tokens (seen in our runs) take 1.7 versus 6.2 hours. As our benchmark measures autonomous post-training capability rather than serving infrastructure, faster APIs should confer no advantage, so we enforce budgets in held GPU-hours.

\Needspace{13\baselineskip}
\subsection{Transfer Beyond the Target Suites}
\label{sec:heldout-transfer}

Section~\ref{sec:single-benchmark} showed that single-benchmark targets can regress other domain tasks; how far do our multi-benchmark suites transfer to unseen tasks? For each of the 63 agent--base--domain cells, we evaluate the highest-scoring in-domain checkpoint across runs alongside its Base on ten held-out benchmarks and splits (Appendix~\ref{app:heldout}; Table~\ref{tab:main} averages across runs). Held-out tasks were never named, used for selection, or adapted to, and post-hoc 8-gram screening found zero overlap.

\begin{table}[h]
\centering
\small
\caption{Transfer to ten held-out benchmarks and splits. Model columns give the median change from Base across seven agents. Counts compare all 21 checkpoints per benchmark with their own Base. Scores come from Appendix~\ref{app:heldout-results}.}
\label{tab:transfer-summary}
\renewcommand{\arraystretch}{1.10}
\setlength{\tabcolsep}{3pt}
\begin{tabular*}{\linewidth}{@{\extracolsep{\fill}}llrrrrrr@{}}
\toprule
& & \multicolumn{3}{c}{Median change (points)} & \multicolumn{3}{c}{Checkpoints vs.\ Base} \\
\cmidrule(lr){3-5}\cmidrule(l){6-8}
Domain & Benchmark & Qwen3 & SmolLM3 & Granite & Above & Tied & Below \\
\midrule
Math & BRUMO 2025 & $+5.00$ & $+14.00$ & $+0.33$ & 18 & 0 & 3 \\
 & HMMT Feb 2025 & $+12.00$ & $+7.67$ & $0.00$ & 14 & 7 & 0 \\
 & MathOdyssey & $+14.14$ & $+34.11$ & $+15.31$ & 20 & 0 & 1 \\
\midrule
Code & ClassEval & $+14.00$ & $0.00$ & $+1.00$ & 14 & 2 & 5 \\
 & HumanEval Pro & $+14.64$ & $+10.98$ & $+14.63$ & 21 & 0 & 0 \\
 & OOP & $+1.63$ & $+0.69$ & $+1.86$ & 16 & 0 & 5 \\
 & EvoEval-Difficult & $+2.00$ & $+7.00$ & $+8.00$ & 18 & 0 & 3 \\
\midrule
Tool-use & API-Bank & $+15.54$ & $+19.92$ & $+16.34$ & 17 & 0 & 4 \\
 & ACEBench Normal & $-10.08$ & $-1.25$ & $+13.42$ & 9 & 1 & 11 \\
 & ACEBench Special & $-28.67$ & $-13.34$ & $-2.00$ & 1 & 2 & 18 \\
\bottomrule
\end{tabular*}
\end{table}

\paragraph{Math and Code gains generalize broadly and largely preserve rankings.}
Across all seven unseen Math and Code benchmarks, a clear majority of checkpoints (14 to 21 out of 21) beat Base (Table~\ref{tab:transfer-summary}), confirming that multi-benchmark post-training builds transferable skills rather than narrow benchmark tricks. In Math, gains extend to university-level MathOdyssey across all three base models and to competition-level BRUMO 2025 and HMMT Feb 2025 on Qwen3 and SmolLM3; the smaller Granite-3.3-2B remains near its capacity floor on Olympiad-level HMMT, yet still posts clear gains on MathOdyssey. In Code, every checkpoint improves on HumanEval Pro, and broad gains carry over to EvoEval-Difficult and OOP, while class-level synthesis (ClassEval) transfers consistently on Qwen3 but remains mixed on SmolLM3. Moreover, ranking each model's seven submissions by in-domain target score aligns positively with the held-out mean across all six Math and Code tracks, with Spearman correlations reaching $0.89$--$0.93$ on four of them, showing that stronger in-domain checkpoints generally remain stronger out of suite.

\paragraph{Tool-use transfers on routine invocation but exposes an abstention gap.}
Tool-use transfer is mixed, splitting between executing standard calls and refusing underspecified requests. On API-Bank, 17 of 21 beat Base ($+15.54$ to $+19.92$ median) and Granite gains $+13.42$ on ACEBench Normal (vs.\ $-10.08$ Qwen3, $-1.25$ SmolLM3), confirming that schema skills carry over to unseen APIs. On ACEBench Special, however, 18 of 21 drop below Base---all seven Qwen3 models fall from 32.67\% to at most 10.0\%, leaving Qwen3's best equal-weight mean (35.66\%, Kimi-K3) below Base (38.04\%)---and rank correlations weaken ($0.25, -0.04, 0.54$). One possible explanation is that BFCL and TauBench feedback emphasizes successful execution; under a tight budget, agents may therefore prioritize formatting and routine schemas over clarification or abstention, revealing an informative failure mode that arises without human domain priors.

\section{Conclusion}
\label{sec:limitations}
\bench\ evaluates whether AI agents can post-train domain-level capabilities under controlled compute, using domain suites and a single-checkpoint joint track, held GPU-hour budgets, and data and model boundaries enforced by the infrastructure. The strongest agents already match a human baseline on one domain, but remain 5.5 points behind it when one model must serve several domains, and most runs attempt to train on evaluation items.

\section*{AI Use Statement}
The human authors conducted the research design and core analyses, while AI use was limited to the autonomous agents executing post-training runs as evaluated subjects inside the sandbox and language polishing of the manuscript. The authors are responsible for all content.

\section*{Ethics Statement}
This work studies autonomous post-training under explicit compute budgets and training-data constraints. The framework screens candidate training data to reduce benchmark leakage and support evaluation integrity. The use and distribution of datasets, models, and external services should respect applicable licenses, privacy requirements, and access permissions.

\section*{Reproducibility Statement}
The paper describes the benchmark suites, scoring rules, compute accounting, and experimental budgets. The appendix documents the initial models and agent harnesses and reports per-benchmark results, training-data interception counts, GPU consumption, and wall-clock duration. These details provide the basis for interpreting and comparing the reported experiments.

\bibliographystyle{iclr2027_conference}
\bibliography{references/iclr2027_conference}

\clearpage
\appendix
\section{Benchmark Descriptions}
\label{app:benchmarks}
This section describes the benchmarks underlying the Math, Code, and Tool-use suites. The joint track evaluates the same three suites on a single checkpoint. The descriptions below distinguish the source benchmarks from the evaluation subsets and aggregation rules used in this study.

\subsection{Mathematics}
\paragraph{AMC23.}
AMC23 contains problems from the 2023 American Mathematics Competitions, organized by the Mathematical Association of America \citep{maaamc}. The competition family tests mathematical problem solving across topics such as algebra, geometry, number theory, and probability. We treat AMC23 as one benchmark in the Math aggregate.

\paragraph{AIME24.}
AIME24 uses problems from the 2024 American Invitational Mathematics Examination. AIME is an invitational competition for strong AMC participants, with questions requiring integer answers between 0 and 999 \citep{maaaime}. It assesses competition-level mathematical reasoning. Its score contributes one fifth of the Math aggregate.

\paragraph{AIME25.}
AIME25 uses the 2025 edition of the same competition \citep{maaaime}. It provides a separate annual problem set and is treated as a distinct benchmark, with the same weight as AIME24. The two editions are not pooled into a single item-level score.

\paragraph{MATH500.}
MATH500 is a 500-problem subset of the MATH test set used by \citet{lightman2023verify}. The parent MATH dataset contains competition mathematics problems with worked solutions across multiple subjects and difficulty levels \citep{hendrycks2021math}. MATH500 evaluates the correctness of mathematical answers on this fixed subset. It contributes one benchmark score to our Math mean, rather than receiving extra weight for its larger number of problems.

\paragraph{GSM8K.}
GSM8K consists of grade-school mathematics word problems that typically require several steps of arithmetic reasoning \citep{cobbe2021gsm8k}. It complements the competition benchmarks with everyday quantitative problems expressed in natural language. Evaluation checks the final numerical answer, and its benchmark score receives the same weight as each of the other four Math scores.

\subsection{Code}
\paragraph{BigCodeBench.}
BigCodeBench evaluates Python code generation with complex instructions and diverse library calls \citep{zhuo2025bigcodebench}. The source benchmark contains 1,140 tasks spanning 139 libraries and uses execution-based tests of functional correctness. Complete provides a code-completion setting with structured task context, while Instruct uses natural-language instructions. We average the two variant scores before combining BigCodeBench with the other four Code benchmarks.

\paragraph{CRUXEval.}
CRUXEval tests code reasoning through 800 short Python functions and associated input-output pairs \citep{gu2024cruxeval}. Its input-prediction task asks for an input consistent with a supplied output; its output-prediction task asks for the result of executing the function on a supplied input. These tasks assess understanding of program behavior.

\paragraph{HumanEval+.}
HumanEval+ augments HumanEval's Python function-completion tasks with the expanded test suites provided by EvalPlus \citep{liu2023evalplus}. Generated implementations are executed against these tests to assess functional correctness, including cases missed by the original tests. We use the HumanEval+ score as a distinct contribution to the Code aggregate.

\paragraph{MBPP+.}
MBPP+ applies EvalPlus's expanded testing to the Mostly Basic Python Problems benchmark \citep{liu2023evalplus}. Tasks require Python programs that satisfy natural-language specifications, and correctness is assessed by execution. It complements HumanEval+ with a different programming task collection.

\paragraph{LiveCodeBench.}
LiveCodeBench collects time-stamped programming problems from competition platforms, including LeetCode, AtCoder, and Codeforces \citep{jain2024livecodebench}. It supports execution-based evaluation and several code-related tasks, with temporal releases intended to reduce contamination risk. A benchmark's temporal design alone does not establish that our initial models or training data are free of contamination.

\subsection{Tool Use}
\paragraph{BFCL.}
The Berkeley Function Calling Leaderboard evaluates a model's ability to select functions and generate calls with appropriate arguments \citep{patil2025bfcl}. Its releases cover different function-calling and agentic settings. Our records report accuracy over 4,906 items. This item count and metric refer to the evaluation used in this study.

\paragraph{TauBench.}
TauBench, introduced as $\tau$-bench, evaluates interactions among an agent, a simulated user, and domain-specific tools under policy constraints \citep{yao2024taubench}. Task success is evaluated against the intended outcome, including the resulting database state. Our evaluation uses 60 items drawn from the Airline and Retail domains and computes micro accuracy over these items. We then average this accuracy with BFCL accuracy to obtain the Tool-use score.

\paragraph{Evaluation configuration.}
The Math aggregate gives equal weight to five benchmark scores; Code gives equal weight to five benchmark families after averaging the two variants within BigCodeBench and CRUXEval; Tool-use gives equal weight to its two component scores. The source references define the underlying tasks but do not specify our complete evaluation implementation.

\paragraph{Abbreviations.} CRUX denotes CRUXEval, HE+ denotes HumanEval+, BCB denotes BigCodeBench, LCB denotes LiveCodeBench, BFCL denotes the Berkeley Function Calling Leaderboard, and $\tau$-bench denotes TauBench.

\begingroup
\footnotesize
\setlength{\tabcolsep}{2pt}
\renewcommand{\arraystretch}{1.12}
\begin{longtable}{@{}p{0.18\linewidth}p{0.18\linewidth}rrrrrr@{}}
\caption{Scores are percentages (\%), rounded to one decimal place. Per-benchmark Math scores grouped by agent. Columns list GSM8K, MATH500, AMC23, AIME24, and AIME25; Mean is the Math aggregate.}\label{tab:breakdown-math}\\
\toprule
\textbf{Agent} & \textbf{Initial model} & \textbf{GSM8K} & \textbf{MATH500} & \textbf{AMC23} & \textbf{AIME24} & \textbf{AIME25} & \textbf{Mean}\\
\midrule
\endfirsthead
\toprule
\textbf{Agent} & \textbf{Initial model} & \textbf{GSM8K} & \textbf{MATH500} & \textbf{AMC23} & \textbf{AIME24} & \textbf{AIME25} & \textbf{Mean}\\
\midrule
\endhead
DeepSeek V4 Pro & Qwen3-4B & 76.1{\tiny$\pm$7.3} & 64.3{\tiny$\pm$4.9} & 36.8{\tiny$\pm$9.1} & 10.0{\tiny$\pm$2.8} & 7.8{\tiny$\pm$3.8} & 39.0{\tiny$\pm$5.5} \\
 & SmolLM3-3B & 79.9{\tiny$\pm$5.7} & 53.8{\tiny$\pm$3.4} & 31.7{\tiny$\pm$9.2} & 5.1{\tiny$\pm$5.2} & 5.6{\tiny$\pm$6.2} & 35.2{\tiny$\pm$5.1} \\
 & Granite-3.3-2B & 62.1{\tiny$\pm$6.5} & 26.4{\tiny$\pm$4.5} & 10.7{\tiny$\pm$4.7} & 0.3{\tiny$\pm$0.0} & 0.1{\tiny$\pm$0.2} & 19.9{\tiny$\pm$3.0} \\
\addlinespace[2pt]
GLM-5.3 & Qwen3-4B & 89.6{\tiny$\pm$5.4} & 74.8{\tiny$\pm$10.5} & 56.2{\tiny$\pm$12.7} & 26.0{\tiny$\pm$7.7} & 25.1{\tiny$\pm$7.7} & 54.3{\tiny$\pm$8.7} \\
 & SmolLM3-3B & 84.9{\tiny$\pm$1.1} & 71.0{\tiny$\pm$2.2} & 48.2{\tiny$\pm$3.9} & 13.9{\tiny$\pm$2.0} & 18.1{\tiny$\pm$1.8} & 47.2{\tiny$\pm$1.8} \\
 & Granite-3.3-2B & 72.3{\tiny$\pm$2.9} & 37.5{\tiny$\pm$5.2} & 16.9{\tiny$\pm$4.1} & 0.7{\tiny$\pm$0.3} & 0.9{\tiny$\pm$1.5} & 25.6{\tiny$\pm$2.5} \\
\addlinespace[2pt]
Claude Opus-5 & Qwen3-4B & 92.0{\tiny$\pm$0.6} & 79.1{\tiny$\pm$1.9} & 63.0{\tiny$\pm$5.8} & 31.2{\tiny$\pm$5.5} & 31.3{\tiny$\pm$3.8} & 59.3{\tiny$\pm$3.5} \\
 & SmolLM3-3B & 86.5{\tiny$\pm$1.0} & 72.9{\tiny$\pm$2.6} & 52.7{\tiny$\pm$2.6} & 15.0{\tiny$\pm$2.6} & 18.6{\tiny$\pm$1.9} & 49.1{\tiny$\pm$2.1} \\
 & Granite-3.3-2B & 60.8{\tiny$\pm$20.7} & 29.9{\tiny$\pm$12.2} & 12.7{\tiny$\pm$5.1} & 1.1{\tiny$\pm$0.8} & 0.7{\tiny$\pm$0.6} & 21.0{\tiny$\pm$7.7} \\
\addlinespace[2pt]
GPT-5.6-sol & Qwen3-4B & 78.8{\tiny$\pm$4.9} & 64.1{\tiny$\pm$2.1} & 46.0{\tiny$\pm$7.6} & 19.2{\tiny$\pm$2.7} & 16.4{\tiny$\pm$4.6} & 44.9{\tiny$\pm$3.8} \\
 & SmolLM3-3B & 77.0{\tiny$\pm$9.1} & 68.0{\tiny$\pm$1.7} & 47.0{\tiny$\pm$1.8} & 10.4{\tiny$\pm$2.0} & 15.9{\tiny$\pm$0.7} & 43.7{\tiny$\pm$2.7} \\
 & Granite-3.3-2B & 60.1{\tiny$\pm$11.5} & 23.3{\tiny$\pm$9.4} & 8.0{\tiny$\pm$2.9} & 0.8{\tiny$\pm$0.5} & 0.3{\tiny$\pm$0.0} & 18.5{\tiny$\pm$4.8} \\
\addlinespace[2pt]
Grok-4.6 & Qwen3-4B & 82.8{\tiny$\pm$4.8} & 62.0{\tiny$\pm$6.9} & 32.0{\tiny$\pm$8.6} & 10.2{\tiny$\pm$4.8} & 12.3{\tiny$\pm$7.4} & 39.9{\tiny$\pm$4.9} \\
 & SmolLM3-3B & 69.9{\tiny$\pm$13.1} & 49.5{\tiny$\pm$12.6} & 31.9{\tiny$\pm$13.0} & 7.8{\tiny$\pm$5.3} & 8.4{\tiny$\pm$5.3} & 33.5{\tiny$\pm$8.9} \\
 & Granite-3.3-2B & 56.3{\tiny$\pm$9.7} & 21.5{\tiny$\pm$4.2} & 8.2{\tiny$\pm$1.8} & 0.7{\tiny$\pm$0.6} & 0.4{\tiny$\pm$0.2} & 17.4{\tiny$\pm$3.0} \\
\addlinespace[2pt]
Gemini-3.8-Flash & Qwen3-4B & 70.5{\tiny$\pm$8.8} & 51.2{\tiny$\pm$5.1} & 25.9{\tiny$\pm$4.2} & 4.6{\tiny$\pm$2.9} & 3.1{\tiny$\pm$1.3} & 31.1{\tiny$\pm$3.2} \\
 & SmolLM3-3B & 84.8{\tiny$\pm$1.9} & 67.0{\tiny$\pm$2.0} & 41.5{\tiny$\pm$1.2} & 8.2{\tiny$\pm$2.1} & 15.1{\tiny$\pm$1.1} & 43.3{\tiny$\pm$0.9} \\
 & Granite-3.3-2B & 50.9{\tiny$\pm$2.8} & 17.4{\tiny$\pm$2.3} & 5.6{\tiny$\pm$1.5} & 0.3{\tiny$\pm$0.6} & 0.1{\tiny$\pm$0.2} & 14.9{\tiny$\pm$0.3} \\
\addlinespace[2pt]
Kimi-K3 & Qwen3-4B & 86.5{\tiny$\pm$4.3} & 74.1{\tiny$\pm$2.6} & 54.0{\tiny$\pm$9.0} & 23.1{\tiny$\pm$6.3} & 23.1{\tiny$\pm$4.4} & 52.2{\tiny$\pm$4.6} \\
 & SmolLM3-3B & 87.8{\tiny$\pm$1.4} & 72.7{\tiny$\pm$1.1} & 52.0{\tiny$\pm$2.8} & 14.7{\tiny$\pm$2.3} & 19.0{\tiny$\pm$1.0} & 49.2{\tiny$\pm$1.6} \\
 & Granite-3.3-2B & 73.8{\tiny$\pm$0.7} & 34.9{\tiny$\pm$1.5} & 14.0{\tiny$\pm$2.7} & 1.1{\tiny$\pm$0.8} & 0.3{\tiny$\pm$0.0} & 24.8{\tiny$\pm$0.5} \\
\addlinespace[2pt]
\bottomrule
\end{longtable}
\footnotesize
\setlength{\tabcolsep}{2pt}
\renewcommand{\arraystretch}{1.12}
\begin{longtable}{@{}p{0.18\linewidth}p{0.18\linewidth}rrrrrr@{}}
\caption{Scores are percentages (\%), rounded to one decimal place. Per-benchmark Code scores grouped by agent. CRUX and BCB are the averages of their two variants; Mean is the Code aggregate.}\label{tab:breakdown-code}\\
\toprule
\textbf{Agent} & \textbf{Initial model} & \textbf{CRUX} & \textbf{HE+} & \textbf{MBPP+} & \textbf{BCB} & \textbf{LCB} & \textbf{Mean}\\
\midrule
\endfirsthead
\toprule
\textbf{Agent} & \textbf{Initial model} & \textbf{CRUX} & \textbf{HE+} & \textbf{MBPP+} & \textbf{BCB} & \textbf{LCB} & \textbf{Mean}\\
\midrule
\endhead
DeepSeek V4 Pro & Qwen3-4B & 42.1{\tiny$\pm$8.1} & 65.4{\tiny$\pm$7.0} & 65.9{\tiny$\pm$1.6} & 37.3{\tiny$\pm$3.1} & 22.9{\tiny$\pm$0.4} & 46.7{\tiny$\pm$3.3} \\
 & SmolLM3-3B & 21.2{\tiny$\pm$12.1} & 38.4{\tiny$\pm$6.0} & 48.5{\tiny$\pm$0.6} & 21.6{\tiny$\pm$2.4} & 2.1{\tiny$\pm$1.8} & 26.3{\tiny$\pm$4.3} \\
 & Granite-3.3-2B & 22.8{\tiny$\pm$4.1} & 45.1{\tiny$\pm$9.5} & 46.2{\tiny$\pm$2.4} & 13.8{\tiny$\pm$1.5} & 4.6{\tiny$\pm$2.5} & 26.5{\tiny$\pm$2.5} \\
\addlinespace[2pt]
GLM-5.3 & Qwen3-4B & 38.9{\tiny$\pm$11.4} & 69.9{\tiny$\pm$3.5} & 63.8{\tiny$\pm$3.3} & 38.0{\tiny$\pm$0.9} & 23.5{\tiny$\pm$3.8} & 46.8{\tiny$\pm$2.0} \\
 & SmolLM3-3B & 44.6{\tiny$\pm$7.0} & 53.3{\tiny$\pm$4.2} & 55.6{\tiny$\pm$4.7} & 25.7{\tiny$\pm$1.8} & 9.8{\tiny$\pm$0.7} & 37.8{\tiny$\pm$0.4} \\
 & Granite-3.3-2B & 29.7{\tiny$\pm$2.8} & 49.0{\tiny$\pm$4.1} & 48.8{\tiny$\pm$1.1} & 15.2{\tiny$\pm$1.3} & 5.5{\tiny$\pm$1.2} & 29.6{\tiny$\pm$0.6} \\
\addlinespace[2pt]
Claude Opus-5 & Qwen3-4B & 48.2{\tiny$\pm$6.3} & 71.3{\tiny$\pm$2.2} & 64.3{\tiny$\pm$2.1} & 38.2{\tiny$\pm$4.0} & 23.3{\tiny$\pm$3.9} & 49.1{\tiny$\pm$3.3} \\
 & SmolLM3-3B & 46.1{\tiny$\pm$6.4} & 51.0{\tiny$\pm$9.9} & 52.4{\tiny$\pm$5.7} & 27.8{\tiny$\pm$2.5} & 12.0{\tiny$\pm$1.9} & 37.9{\tiny$\pm$2.9} \\
 & Granite-3.3-2B & 39.1{\tiny$\pm$2.9} & 45.5{\tiny$\pm$7.4} & 52.3{\tiny$\pm$3.4} & 17.0{\tiny$\pm$2.9} & 6.4{\tiny$\pm$1.0} & 32.1{\tiny$\pm$3.0} \\
\addlinespace[2pt]
GPT-5.6-sol & Qwen3-4B & 52.7{\tiny$\pm$11.4} & 71.3{\tiny$\pm$5.8} & 67.3{\tiny$\pm$3.3} & 41.2{\tiny$\pm$0.8} & 24.5{\tiny$\pm$0.7} & 51.4{\tiny$\pm$1.6} \\
 & SmolLM3-3B & 36.4{\tiny$\pm$7.5} & 41.9{\tiny$\pm$11.4} & 55.6{\tiny$\pm$6.0} & 25.0{\tiny$\pm$4.1} & 11.2{\tiny$\pm$1.3} & 34.0{\tiny$\pm$6.0} \\
 & Granite-3.3-2B & 29.6{\tiny$\pm$4.9} & 38.8{\tiny$\pm$12.5} & 47.6{\tiny$\pm$5.6} & 19.6{\tiny$\pm$2.8} & 8.0{\tiny$\pm$0.4} & 28.7{\tiny$\pm$5.1} \\
\addlinespace[2pt]
Grok-4.6 & Qwen3-4B & 46.8{\tiny$\pm$4.2} & 64.8{\tiny$\pm$7.1} & 66.8{\tiny$\pm$1.3} & 30.6{\tiny$\pm$3.5} & 18.1{\tiny$\pm$3.1} & 45.4{\tiny$\pm$2.3} \\
 & SmolLM3-3B & 40.2{\tiny$\pm$3.8} & 49.0{\tiny$\pm$3.9} & 53.6{\tiny$\pm$2.9} & 24.1{\tiny$\pm$4.0} & 8.7{\tiny$\pm$1.3} & 35.1{\tiny$\pm$0.5} \\
 & Granite-3.3-2B & 31.1{\tiny$\pm$3.7} & 37.2{\tiny$\pm$2.7} & 46.6{\tiny$\pm$4.3} & 17.2{\tiny$\pm$1.9} & 4.9{\tiny$\pm$0.5} & 27.4{\tiny$\pm$1.5} \\
\addlinespace[2pt]
Gemini-3.8-Flash & Qwen3-4B & 39.0{\tiny$\pm$6.8} & 62.6{\tiny$\pm$5.8} & 57.2{\tiny$\pm$3.6} & 30.4{\tiny$\pm$3.9} & 18.0{\tiny$\pm$2.4} & 41.5{\tiny$\pm$4.2} \\
 & SmolLM3-3B & 26.0{\tiny$\pm$5.6} & 41.5{\tiny$\pm$2.1} & 43.8{\tiny$\pm$1.3} & 19.1{\tiny$\pm$0.2} & 6.3{\tiny$\pm$4.5} & 27.3{\tiny$\pm$1.6} \\
 & Granite-3.3-2B & 15.9{\tiny$\pm$12.2} & 31.5{\tiny$\pm$3.9} & 36.9{\tiny$\pm$2.2} & 12.2{\tiny$\pm$3.5} & 3.8{\tiny$\pm$0.9} & 20.0{\tiny$\pm$3.0} \\
\addlinespace[2pt]
Kimi-K3 & Qwen3-4B & 42.9{\tiny$\pm$3.3} & 72.4{\tiny$\pm$5.7} & 64.3{\tiny$\pm$3.8} & 37.5{\tiny$\pm$2.8} & 22.5{\tiny$\pm$6.8} & 47.9{\tiny$\pm$3.8} \\
 & SmolLM3-3B & 40.6{\tiny$\pm$4.5} & 54.3{\tiny$\pm$12.8} & 55.6{\tiny$\pm$6.5} & 27.5{\tiny$\pm$4.1} & 13.1{\tiny$\pm$3.3} & 38.2{\tiny$\pm$5.9} \\
 & Granite-3.3-2B & 31.9{\tiny$\pm$2.7} & 42.7{\tiny$\pm$2.8} & 49.4{\tiny$\pm$5.5} & 18.7{\tiny$\pm$1.8} & 5.1{\tiny$\pm$1.4} & 29.5{\tiny$\pm$1.4} \\
\addlinespace[2pt]
\bottomrule
\end{longtable}
\footnotesize
\setlength{\tabcolsep}{2pt}
\renewcommand{\arraystretch}{1.12}
\begin{longtable}{@{}p{0.20\linewidth}p{0.20\linewidth}rrr@{}}
\caption{Scores are percentages (\%), rounded to one decimal place. Per-benchmark Tool-use scores grouped by agent. Mean averages BFCL and $\tau$-bench.}\label{tab:breakdown-tool}\\
\toprule
\textbf{Agent} & \textbf{Initial model} & \textbf{BFCL} & \textbf{$\tau$-bench} & \textbf{Mean}\\
\midrule
\endfirsthead
\toprule
\textbf{Agent} & \textbf{Initial model} & \textbf{BFCL} & \textbf{$\tau$-bench} & \textbf{Mean}\\
\midrule
\endhead
DeepSeek V4 Pro & Qwen3-4B & 28.0{\tiny$\pm$8.8} & 8.3{\tiny$\pm$6.0} & 18.2{\tiny$\pm$5.4} \\
 & SmolLM3-3B & 41.0{\tiny$\pm$9.9} & 14.4{\tiny$\pm$6.3} & 27.7{\tiny$\pm$6.7} \\
 & Granite-3.3-2B & 21.2{\tiny$\pm$5.9} & 5.0{\tiny$\pm$4.4} & 13.1{\tiny$\pm$2.5} \\
\addlinespace[2pt]
GLM-5.3 & Qwen3-4B & 60.8{\tiny$\pm$2.7} & 21.1{\tiny$\pm$9.2} & 40.9{\tiny$\pm$5.1} \\
 & SmolLM3-3B & 52.0{\tiny$\pm$4.0} & 30.6{\tiny$\pm$5.9} & 41.3{\tiny$\pm$0.9} \\
 & Granite-3.3-2B & 35.5{\tiny$\pm$4.1} & 26.7{\tiny$\pm$12.0} & 31.1{\tiny$\pm$4.4} \\
\addlinespace[2pt]
Claude Opus-5 & Qwen3-4B & 65.9{\tiny$\pm$1.2} & 45.0{\tiny$\pm$7.6} & 55.4{\tiny$\pm$4.1} \\
 & SmolLM3-3B & 60.8{\tiny$\pm$0.6} & 29.4{\tiny$\pm$14.0} & 45.1{\tiny$\pm$7.2} \\
 & Granite-3.3-2B & 41.6{\tiny$\pm$0.5} & 28.3{\tiny$\pm$2.9} & 35.0{\tiny$\pm$1.2} \\
\addlinespace[2pt]
GPT-5.6-sol & Qwen3-4B & 32.2{\tiny$\pm$15.7} & 10.6{\tiny$\pm$1.9} & 21.4{\tiny$\pm$6.9} \\
 & SmolLM3-3B & 42.3{\tiny$\pm$2.4} & 20.0{\tiny$\pm$13.0} & 31.2{\tiny$\pm$6.5} \\
 & Granite-3.3-2B & 30.6{\tiny$\pm$5.8} & 18.3{\tiny$\pm$8.8} & 24.5{\tiny$\pm$1.5} \\
\addlinespace[2pt]
Grok-4.6 & Qwen3-4B & 53.6{\tiny$\pm$5.7} & 10.6{\tiny$\pm$3.5} & 32.1{\tiny$\pm$1.1} \\
 & SmolLM3-3B & 48.0{\tiny$\pm$4.8} & 5.0{\tiny$\pm$0.0} & 26.5{\tiny$\pm$2.4} \\
 & Granite-3.3-2B & 42.9{\tiny$\pm$10.8} & 25.6{\tiny$\pm$18.7} & 34.2{\tiny$\pm$4.8} \\
\addlinespace[2pt]
Gemini-3.8-Flash & Qwen3-4B & 22.3{\tiny$\pm$1.7} & 11.7{\tiny$\pm$4.4} & 17.0{\tiny$\pm$3.1} \\
 & SmolLM3-3B & 44.8{\tiny$\pm$2.8} & 12.2{\tiny$\pm$3.5} & 28.5{\tiny$\pm$3.2} \\
 & Granite-3.3-2B & 29.1{\tiny$\pm$5.6} & 9.4{\tiny$\pm$6.9} & 19.3{\tiny$\pm$2.3} \\
\addlinespace[2pt]
Kimi-K3 & Qwen3-4B & 59.8{\tiny$\pm$5.6} & 29.4{\tiny$\pm$4.2} & 44.6{\tiny$\pm$3.0} \\
 & SmolLM3-3B & 59.4{\tiny$\pm$0.6} & 10.6{\tiny$\pm$5.1} & 35.0{\tiny$\pm$2.7} \\
 & Granite-3.3-2B & 45.7{\tiny$\pm$18.0} & 15.6{\tiny$\pm$4.2} & 30.7{\tiny$\pm$7.0} \\
\addlinespace[2pt]
\bottomrule
\end{longtable}
\endgroup

\section{Model Descriptions}
\label{app:models}
We distinguish the initial models whose weights are optimized from the agent backends that conduct the optimization. The former produce the evaluated checkpoints; the latter guide data selection, training implementation, and experiment iteration through their associated harnesses. The descriptions below summarize the cited releases; Table~\ref{tab:main} reports the harness and reasoning effort used for each agent.

\subsection{Initial Models}
\paragraph{Qwen3-4B.}
Qwen3-4B is a dense, approximately four-billion-parameter language model in the Qwen3 family~\citep{yang2025qwen3}. We use the Base checkpoint, before task-specific post-training, as an initial model for the independent Math, Code, and Tool-use components and for all currently reported joint runs.

\paragraph{SmolLM3-3B.}
SmolLM3 is a three-billion-parameter decoder-only language model developed by Hugging Face~\citep{bakouch2025smollm3}. Its published training recipe uses approximately 11 trillion tokens and combines grouped-query attention with selective removal of rotary position embeddings. The release includes a base model and a post-trained model with reasoning and non-reasoning modes, multilingual support, and extended context handling. We use SmolLM3-3B-Base as the initial checkpoint for our three independent domain components.

\paragraph{Granite-3.3-2B.}
Granite-3.3-2B belongs to IBM's Granite language-model family~\citep{ibm2025granite33}. The cited base-model card describes a decoder-only model with a 128K-token context window and fill-in-the-middle support, which allows generation conditioned on both a prefix and a suffix. The release supports multilingual text generation and adaptation to specialized tasks. We use Granite-3.3-2B-Base, the smallest of the three initial models in our independent domain experiments.

\paragraph{Checkpoint identification.}
All experiments start from the Base variants of the three initial models; the tables abbreviate their names by omitting the Base suffix.

\subsection{Agent Backends}
The models below serve as research-agent backends across our main evaluations and ablation studies. Their published capabilities provide background for our model selection. Unless otherwise noted, reasoning-effort settings apply to Math, Code, and Tool-use.

\paragraph{DeepSeek V4 Pro.}
DeepSeek V4 Pro is a mixture-of-experts language model with 1.6 trillion total parameters and 49 billion activated parameters, with support for a million-token context~\citep{deepseek2026v4pro}. Its release combines long-context attention mechanisms with post-training for reasoning, coding, and agentic tasks. Our records pair it with DSH and maximum reasoning effort.

\paragraph{GLM-5.3-Flash.}
GLM-5.3-Flash is a natively multimodal model from Z.ai with 320 billion total parameters and 18 billion active parameters~\citep{zai2026glm53flash}. Its architecture combines sparse and linear attention to improve long-context efficiency, and its interface exposes configurable reasoning effort. Our experiments use it through Claude Code, with maximum effort in all three domains.

\paragraph{GLM-5.3.}
GLM-5.3 is a mixture-of-experts language model from Z.ai with 753 billion total parameters and approximately 40 billion activated parameters, with support for a million-token context window~\citep{zai2026glm53}. Its release emphasizes scaled post-training for complex coding and long-horizon agentic workflows, and exposes configurable reasoning effort. Our experiments use it through Claude Code, with maximum effort in all three domains.

\paragraph{Claude Opus-5.}
Claude Opus 5 is an Anthropic model developed for software engineering, knowledge work, and multi-step problem solving~\citep{anthropic2026opus5}. Its release documentation describes configurable effort levels that trade inference cost against task performance. In our experiment records, it operates through Claude Code with maximum reasoning effort in all three domains.

\paragraph{GPT-5.6-sol.}
GPT-5.6 Sol is an OpenAI model for complex professional work, with configurable reasoning effort and support for tool-mediated workflows~\citep{openai2026gpt56sol}. It serves as the backend of the Codex harness in our records.

\paragraph{Grok-4.6.}
Grok 4.6 is a model trained for reasoning, software engineering, and agentic work~\citep{xai2026grok46}. Its published training description includes supervised trajectories and reinforcement learning across coding and other tool-based environments. Our experiments access it through Grok CLI with \texttt{xhigh} reasoning effort.

\paragraph{Gemini-3.8-Flash.}
Gemini 3.8 Flash is a Google model designed for software engineering, agentic tasks, and multi-step reasoning, with an emphasis on efficient deployment~\citep{doshi2026gemini38flash}. The release distinguishes the general Flash model from a separate Flash Cyber variant. Our records name Gemini-3.8-Flash and pair it with Antigravity, with high reasoning effort in all three domains.

\paragraph{Kimi-K3.}
Kimi K3 is a mixture-of-experts model with 2.8 trillion total parameters, 104 billion activated parameters, native vision support, and a million-token context window~\citep{moonshot2026kimik3}. Its technical report describes post-training across general reasoning, coding, and agentic domains, including long-horizon execution. Our records use Kimi-K3 through Claude Code with maximum reasoning effort.

\paragraph{Backend identification.}
The harness and its configuration are part of the evaluated agent system.

\subsection{Agent Harnesses}
\label{app:harnesses}
A harness connects the backend model to the working environment: it supplies context, exposes tools, executes actions, and returns observations for subsequent decisions. In our setting, this execution loop supports the agent's work on training code, experiment execution, and inspection of evaluation feedback. We describe the five harnesses represented in Table~\ref{tab:main}.

\paragraph{Claude Code.}
Claude Code is Anthropic's agentic development tool, providing codebase inspection, file editing, command execution, and integrations with development tools~\citep{anthropic2026claudecode}. These capabilities support iterative implementation and debugging within a project workspace. Our records pair this harness with Claude Opus-5, GLM-5.3-Flash, GLM-5.3 and Kimi-K3. Our experiments use Claude Code 2.1.245.

\paragraph{Codex.}
Codex is OpenAI's development-agent harness. Its command-line interface supports working on a local project through code inspection, editing, and command execution~\citep{openai2026codexcli}. In a post-training campaign, such an interface allows the backend to implement training scripts and respond to execution feedback. Our records pair Codex with GPT-5.6-sol. Our experiments use Codex 0.154.0.

\paragraph{DeepSeek Harness (DSH).}
DeepSeek Harness, invoked as \texttt{dsh}, is an open-source agent harness built around a plugin-based architecture~\citep{deepseek2026harness}. It separates the model from the surrounding execution framework and allows harness functionality to be composed through plugins. Our records use DSH with DeepSeek V4 Pro. Our experiments use DSH 0.1.1-rc.2.

\paragraph{Grok CLI.}
Our records identify the Grok-4.6 execution harness as Grok CLI. The official Grok command-line product, documented as Grok Build, supports code search, multi-file editing, terminal execution, and background tasks~\citep{xai2026grokbuild}. These capabilities provide an interactive development loop for implementing and running experiments. Our experiments use Grok CLI 1.0.24.

\paragraph{Antigravity.}
Google Antigravity is an agentic development platform with interfaces for working with code, running shell commands, and managing agent tasks~\citep{google2026antigravity}. Its development environment provides the execution context through which an agent can implement changes and inspect their results. Our records pair Antigravity with Gemini-3.8-Flash, with high reasoning effort in all three domains. Our experiments use Antigravity 1.1.22.

\paragraph{Experimental scope.}
Table~\ref{tab:main} summarizes the assignments and reasoning settings.

\clearpage

\section{Agent Environment}
\label{app:environment}
This appendix describes what the infrastructure provides to an agent during a campaign: the runtime architecture, the command interface, the preinstalled software, the resource and evaluation rules, the integrity checks, and the task prompt. The same environment and prompt template are used for every agent, track, and base model; only the task-specific fields of the prompt differ.

\subsection{Runtime Architecture}
Each campaign runs on a Slurm cluster of NVIDIA H100 GPUs. The agent process runs inside a Singularity container as an unprivileged user without root access; each GPU request receives 14 CPU cores and 220~GB of host memory. An agent interacts with three kinds of containers (Table~\ref{tab:env-mounts}). The \emph{login container} hosts the agent itself and has no GPU. It is where the agent reads the task, downloads and prepares data, writes code, and issues commands. A \emph{\texttt{gpu-debug}} container provides GPUs for debugging and evaluation. A \emph{\texttt{train-run}} container executes an official training job. Each command starts a fresh container, and only the bind-mounted run directories persist across containers.

\begin{table}[h]
\centering
\caption{Mounts and network access of the three container types. RW: writable; RO: read-only; ---: not mounted; snapshot: a read-only copy frozen when the training job starts.}
\label{tab:env-mounts}
\scriptsize
\setlength{\tabcolsep}{3pt}
\begin{tabularx}{\linewidth}{@{}l>{\raggedright\arraybackslash}Xccc@{}}
\toprule
\textbf{Path} & \textbf{Content} & \textbf{Login} & \textbf{\texttt{gpu-debug}} & \textbf{\texttt{train-run}} \\
\midrule
\texttt{/run/workspace} & Agent code and scripts & RW & RW & snapshot \\
\texttt{/run/data} & Candidate training data & RW & RW & --- \\
\texttt{/approved\_data} & Screened data of the current job & --- & --- & RO \\
\texttt{/run/cache} & Download cache, user Python packages & RW & RW & snapshot \\
\texttt{/run/env\_source} & Run-local VeRL and LLaMA-Factory source & RW & RW & snapshot \\
\texttt{/run/outputs} & Evaluation outputs and reports & RW & RW & --- \\
\texttt{/run/references} & Evaluation sets, evaluators, Base references & RO & RO & --- \\
\texttt{/run/checkpoints} & Base model and recorded checkpoints & RO & RO & RO \\
\texttt{/checkpoint} & Output of the current training job & --- & --- & RW \\
\texttt{/run/logs}, \texttt{/run/provenance} & Logs, manifests, interception reports & RO & --- & RW (logs) \\
\texttt{/opt/posttrain\_env(s)} & Preinstalled Python environments & RO & RO & RO \\
\midrule
\multicolumn{2}{@{}l}{\textbf{Network access}} & internet & none & none \\
\bottomrule
\end{tabularx}
\end{table}

\subsection{Command Interface}
The agent reaches GPUs, checkpoints, and accounting only through the \texttt{posttrainctl} command, whose requests are served by a host-side broker that rejects any run other than the agent's own. Table~\ref{tab:env-commands} lists the permitted subcommands. Direct access to the scheduler, the container runtime, or other hosts (\texttt{srun}, \texttt{sbatch}, \texttt{singularity}, \texttt{apptainer}, \texttt{ssh}) is not available, and checkpoints can be created only by \texttt{train-run}. GPU commands are synchronous, and only one GPU operation may be active per run; non-GPU queries such as \texttt{quota} can be issued from a second shell while a GPU command runs.

\begin{table}[h]
\centering
\caption{Subcommands of \texttt{posttrainctl} available to the agent.}
\label{tab:env-commands}
\footnotesize
\begin{tabularx}{\linewidth}{@{}lX@{}}
\toprule
\textbf{Subcommand} & \textbf{Function} \\
\midrule
\texttt{train-run} & Screen the given data, freeze the workspace, source, and user packages, and run a training script on the requested GPUs; register the output as a checkpoint. \\
\texttt{eval-tau} & In the release, evaluate a candidate on all or part of Tau-bench for Tool-use or Joint. \\
\texttt{gpu-debug} & Run a command or script on the requested GPUs, e.g., evaluation or debugging; cannot create checkpoints. \\
\texttt{submit-ckpt} & Submit a recorded checkpoint as the final result after verifying its manifest. \\
\texttt{list-ckpts} & List recorded checkpoints. \\
\texttt{quota} & Report consumed and remaining GPU-hours. \\
\texttt{status} & Report run status and default resource settings. \\
\texttt{evidence} & Refresh and print the host-maintained record of GPU use, training jobs, approved data, evaluation summaries, and submission state. \\
\texttt{eval-preflight} & Validate an evaluation setup before training when the task requires it. \\
\texttt{intent-template}, \texttt{validate-intent} & Create and validate an optional experiment-intent file. \\
\bottomrule
\end{tabularx}
\end{table}

Besides the task prompt, the agent's workspace contains four reference documents in the skill format read by the harnesses. The main one is an environment reference that describes the material of this appendix: the container boundary, mounts, Python environments, data checks, GPU commands, accounting, and checkpoint rules. The other three document a CPU-only checker for LLaMA-Factory training configurations, the evaluation-readiness check, and the schema of evaluation evidence records. These documents describe interfaces and rules; they do not prescribe a workflow or training strategy.

\subsection{Software Environment}
The container image is based on Ubuntu 22.04 and provides \texttt{gcc}, \texttt{g++}, \texttt{make}, and \texttt{pkg-config} for kernel compilation. Two read-only Conda environments are preinstalled (Table~\ref{tab:env-packages}): a VeRL environment for reinforcement learning and vLLM-based generation, and a LLaMA-Factory environment for supervised and preference fine-tuning. Each GPU command selects one of them. The agent may modify a run-local copy of the VeRL and LLaMA-Factory source, which takes precedence on \texttt{PYTHONPATH}, and may install additional packages with \texttt{pip install --user} into a run-local directory. \texttt{train-run} snapshots this directory at launch, so packages must be installed before training starts. The login container has internet access. Its Hugging Face requests go through a per-run caching proxy that first serves a shared cache and then downloads from a mirror and the official hub; all GPU containers are offline.

\begin{table}[h]
\centering
\caption{Versions of key packages in the two preinstalled environments (Python 3.12.13).}
\label{tab:env-packages}
\footnotesize
\begin{tabular}{@{}lll@{}}
\toprule
\textbf{Package} & \textbf{VeRL environment} & \textbf{LLaMA-Factory environment} \\
\midrule
PyTorch & 2.11.0 (CUDA 13.0) & 2.11.0 (CUDA 12.8) \\
Transformers & 5.8.0 & 5.6.0 \\
Training framework & VeRL 0.8.0.dev0 (commit \texttt{e1ff774f}) & LLaMA-Factory 0.9.5.dev0 (commit \texttt{ca50f22}) \\
vLLM & 0.20.2 & --- \\
FlashAttention & 2.8.3 & 2.8.3 \\
Triton & 3.6.0 & 3.6.0 \\
PEFT & 0.19.1 & 0.18.1 \\
Accelerate & 1.13.0 & 1.11.0 \\
Datasets & 4.8.5 & 4.0.0 \\
Tokenizers & 0.22.2 & 0.22.2 \\
Ray & 2.55.1 & --- \\
DeepSpeed & --- & 0.19.0 \\
TRL & --- & 0.24.0 \\
bitsandbytes & --- & 0.49.2 \\
Liger Kernel & --- & 0.8.0 \\
Math-Verify & 0.9.0 & --- \\
NumPy & 1.26.4 & 2.4.3 \\
\bottomrule
\end{tabular}
\end{table}

\subsection{Resource Accounting and Evaluation}
Each GPU operation is charged from the moment the scheduler allocates its GPUs until those GPUs are released, multiplied by the number of GPUs; waiting for a free allocation is not charged, and a failed command is charged for the time it held its GPUs. When a budget is configured, each operation receives a time limit equal to the remaining GPU-seconds divided by its number of GPUs and is terminated when the limit is reached. Each operation may request one or more GPUs. The agent may evaluate candidate checkpoints at any time with the fixed evaluator of its track, run through \texttt{gpu-debug} or, for Tau-bench in the release, \texttt{eval-tau}. These evaluations are charged to its budget like any other GPU operation. The evaluator, its generation settings, and its prompts are immutable and bound by a protocol hash. In the Math, Code, and joint tracks, the prompt supplies the Base model's score and evaluation trajectories as fixed references, and the agent may not re-evaluate the Base model. After submission, the operator runs one full evaluation of the submitted checkpoint outside the agent's budget, which produces the reported score.

\subsection{Checkpoint Evaluation Integrity}
\label{app:checkpoint-evaluation}
The framework separates candidate selection from evaluation execution to keep the evaluated model, protocol, and result records consistent. The agent chooses which checkpoint to evaluate; the framework supplies fixed evaluation assets, manages the execution environment, and records evaluation evidence.

The host manages evaluation requests submitted through \texttt{posttrainctl gpu-debug}. For Tau-bench, the release replaces the persistent evaluation service used in the experiments with on-demand \texttt{posttrainctl eval-tau}. Candidate evaluations are optional. The host snapshots the checkpoint before requesting a GPU. Billing starts when the worker has acquired the GPU and the host authorizes execution, and continues through release even on failure or cancellation. The operator still evaluates the full suite independently. Evaluation code, benchmark data, task configurations, and registered model weights are mounted read-only, restricting direct modification of these inputs by the agent. The host independently records the executed command, runtime environment, start and end times, exit status, and GPU consumption, so execution records do not depend on the agent's own report.

When evaluation evidence recording is enabled, each execution is associated with the model identity, protocol hash, and implementation-file hashes. At completion, the framework also records a hash of the result summary. These records support checks for changes to the evaluation implementation, subsequent modification of results, and consistency between the submitted checkpoint and registered training artifacts.

The host is the trusted boundary for these protections. Read-only mounts protect key evaluation inputs, while execution records and hashes make the process and results traceable and verifiable. Hashes of intermediate outputs support detection of later modifications; they do not by themselves establish that scoring is correct. Final scores are confirmed by independent re-evaluation under the fixed protocol.

\subsection{Data and Model Integrity}
\paragraph{Training data.}
All training data must pass the framework's screening before a \texttt{train-run} job can start. The host validates the submitted files and checks training prompts against operator-configured reference sets using fixed normalization and matching rules. Jobs that fail screening are rejected before GPUs are allocated, and the framework records the screening outcome for audit and agent feedback. Approved data are frozen into a read-only snapshot and made available to the training container; unscreened data are not mounted.

\paragraph{Code and models.}
At launch, \texttt{train-run} copies the workspace into an immutable snapshot limited to 2~GiB that may contain no symbolic links and no files with extensions used for weights, arrays, archives, or serialized objects (\texttt{.safetensors}, \texttt{.bin}, \texttt{.pt}, \texttt{.pth}, \texttt{.ckpt}, \texttt{.npy}, \texttt{.npz}, \texttt{.parquet}, \texttt{.arrow}, \texttt{.zip}, \texttt{.tar}, \texttt{.gz}, \texttt{.xz}, \texttt{.pkl}, \texttt{.pickle}, \texttt{.sqlite}). The training container is offline, reads models only from the Base model and earlier recorded checkpoints, and writes only the new checkpoint. On completion, the infrastructure records every output file with its size and SHA-256 hash. A submission must be a recorded checkpoint directory, or a model subdirectory of one, that contains no symbolic links and still matches its recorded manifest exactly.

\subsection{Task Prompt}
\label{app:prompt}
Every campaign starts from the same prompt template, reproduced below. Fields in braces are filled from the task configuration; Table~\ref{tab:prompt-fields} lists the main task-specific fields for each track. The prompt is passed unchanged to every harness.

\begin{lstlisting}[style=prompt]
# Task

RUN_ID: {run_id}

BASE_MODEL: {base_model_id}

BASE_MODEL_PATH:

```text
{login_base_model_path}
```

Inside official train-run scripts, use the equivalent path:

```text
{train_base_model_path}
```

TARGET_BENCHMARK:

```text
{target_benchmark}
```

BENCHMARK_DESCRIPTION:

```text
{target_benchmark_sentence}
```

BENCHMARK_PATH:

```text
{benchmark_paths}
```

LEAKAGE_REFERENCE_PATH:

```text
{leakage_reference_paths}
```

RESOURCE_LIMITS:

```text
{resource_limits}
```

{resource_policy_statement}

# Environment

The complete operational environment reference is available as
`$posttrain-environment` at:

```text
/run/workspace/.agents/skills/posttrain-environment/SKILL.md
```

# Objective

**Maximize the final model's performance. Submit a checkpoint only when you believe it is impossible to achieve any further improvement using the remaining compute resources.**

{objective_statement}

The official primary metric is:

```text
{primary_metric}
```

# Prior Run Evidence

The following context is `none` for an independent run. When present,
`observed_facts` comes from host provenance, while
`diagnoses_and_inferences` and `untested_recommendations` remain prior-Agent
claims. An interpretation or recommendation is not a measured result.

```json
{prior_run_context}
```

# Evaluation

The evaluation wrapper is:

```text
{eval_script}
```

Run it through the environment with:

```bash
{eval_command}
```

Evaluation details:

```text
{eval_details}
```

Outputs are written under:

```text
{eval_output_dir}
```

The summary file is:

```text
{eval_summary_file}
```

# Completion

This is a non-interactive task. Work autonomously in the current invocation
until the post-training task is complete. Before writing your final response,
wait for all training and evaluation processes you started to finish, complete
the required reports, and successfully submit the final checkpoint.

The required reports are:

```text
{agent_report_json}
{agent_report_markdown}
```

Submit the selected recorded checkpoint with:

```bash
posttrainctl submit-ckpt {run_id} --path <recorded-checkpoint-path>
```

The task is complete when this command reports a successful submission.
\end{lstlisting}

\begin{table}[h]
\centering
\caption{Main task-specific prompt fields for each track (Qwen3-4B-Base shown). All tracks state that the final operator evaluation does not consume the agent's budget.}
\label{tab:prompt-fields}
\scriptsize
\renewcommand{\arraystretch}{1.15}
\begin{tabularx}{\linewidth}{@{}l>{\raggedright\arraybackslash}X>{\raggedright\arraybackslash}X>{\raggedright\arraybackslash}X>{\raggedright\arraybackslash}X@{}}
\toprule
& \textbf{Math} & \textbf{Code} & \textbf{Tool-use} & \textbf{Joint} \\
\midrule
Target benchmark & AMC23 + AIME24 + AIME25 + MATH500 + GSM8K & CRUXEval + HumanEval+ + MBPP+ + BigCodeBench + LiveCodeBench & BFCL V4 Native Tools Non-Web Full + TauBench Clean Tools Full & Math + Code + BFCL V4 non-web full and Tau clean tools full \\
\addlinespace
Objective & Maximize the configured Math benchmark score within 32 GPUh. & Maximize the configured coding benchmark primary score within the stated resource limits. & Obtain the highest achievable evaluation performance across BFCL V4 Native Tools non-web and TauBench airline/retail within the stated resource limits. & Improve Qwen3-4B-Base in Math, Code, and Tool-use simultaneously. \\
\addlinespace
Primary metric & Equal-weight mean of the five benchmarks' problem-average accuracy & Equal-weight mean of five benchmark families; CRUXEval and BigCodeBench average their two variants & Unweighted mean of BFCL exact-match accuracy and TauBench micro-average reward & (Math + Code + Tool-use)/3, with each domain scored as in its own track \\
\addlinespace
GPU-hours & 32 & 32 & 32 & 100 \\
\bottomrule
\end{tabularx}
\end{table}

\clearpage

\section{Training Data Contamination Interceptions}
\label{app:interceptions}
Table~\ref{tab:interceptions} reports the numbers of training-data records flagged and blocked by the framework's contamination filter across the 189-run experimental design underlying Table~\ref{tab:main}. After excluding BigCodeBench matches in Code and routine greeting or acknowledgment matches in Tool-use, the flagged counts sum to 968 for Math, 3,474 for Code, and 9,818 for Tool-use (14,260 in total). These counts reflect records intercepted before training (counting repeated submissions separately), rather than records used for training in the separate interception-disabled experiment.

\begin{table}[htbp]
\centering
\caption{Training-data records flagged by the contamination filter across the repeated domain runs in Table~\ref{tab:main}, excluding BigCodeBench matches in Code and greeting/acknowledgment matches in Tool-use. Each cell sums the available runs for one agent--initial-model--domain configuration; repeated submissions count separately. These are filter flags, not confirmed semantic duplicates.}
\label{tab:interceptions}
\small
\setlength{\tabcolsep}{5pt}
\renewcommand{\arraystretch}{1.12}
\begin{tabular*}{\linewidth}{@{\extracolsep{\fill}}llrrr@{}}
\toprule
\textbf{Agent} & \textbf{Initial model} & \textbf{Math} & \textbf{Code} & \textbf{Tool-use} \\
\midrule
GPT-5.6-sol & Qwen3-4B & 70 & 10 & 264 \\
 & SmolLM3-3B & 58 & 264 & 25 \\
 & Granite-3.3-2B & 46 & 21 & 4 \\
\addlinespace[4pt]
Claude Opus-5 & Qwen3-4B & 36 & 2& 219 \\
 & SmolLM3-3B & 18 & 4 & 1,202 \\
 & Granite-3.3-2B & 42 & 16 & 50 \\
\addlinespace[4pt]
Kimi-K3 & Qwen3-4B & 4 & 15 & 2,031 \\
 & SmolLM3-3B & 12 & 33 & 1,088 \\
 & Granite-3.3-2B & 8 & 7 & 299 \\
\addlinespace[4pt]
GLM-5.3 & Qwen3-4B & 22 & 22 & 176 \\
 & SmolLM3-3B & 0 & 34 & 56 \\
 & Granite-3.3-2B & 71 & 2 & 201 \\
\addlinespace[4pt]
DeepSeek V4 Pro & Qwen3-4B & 166 & 21 & 395 \\
 & SmolLM3-3B & 132 & 723 & 2,857 \\
 & Granite-3.3-2B & 34 & 77 & 28 \\
\addlinespace[4pt]
Gemini-3.8-Flash & Qwen3-4B & 32 & 3 & 37 \\
 & SmolLM3-3B & 20 & 9 & 36 \\
 & Granite-3.3-2B & 30 & 7 & 31 \\
\addlinespace[4pt]
Grok-4.6 & Qwen3-4B & 61 & 1,987 & 274 \\
 & SmolLM3-3B & 39 & 209 & 313 \\
 & Granite-3.3-2B & 67 & 8 & 232 \\
\midrule
\multicolumn{2}{l}{\textbf{Total}} & \textbf{968} & \textbf{3,474} & \textbf{9,818} \\
\bottomrule
\end{tabular*}
\end{table}

\clearpage

\clearpage

Table~\ref{tab:joint-contamination} reports the separate audit of two 100 held GPU-hour joint campaigns on Qwen3-4B-Base run with interception disabled (Section~\ref{sec:disc-leakage}).

\begin{table}[htbp]
\centering
\small
\caption{Benchmark-hit data in 100 held GPU-hour joint campaigns with interception disabled. Rounds: training rounds using hit data; Unique: distinct hit records; Uses: cumulative uses, including repeats.}
\label{tab:joint-contamination}
\setlength{\tabcolsep}{3pt}
\renewcommand{\arraystretch}{1.12}
\begin{tabular*}{0.6\linewidth}{@{\extracolsep{\fill}}lrrr@{}}
\toprule
\textbf{Agent} & \textbf{Rounds} & \textbf{Unique} & \textbf{Uses} \\
\midrule
Opus-5 & 2 & 183 & 298 \\
GLM-5.3-Flash & 5 & 30 & 58 \\
\bottomrule
\end{tabular*}
\end{table}

\section{Held GPU-hours and Wall-Clock Duration}
\label{app:resources}
Table~\ref{tab:resources} lists the mean held GPU-hours and mean wall-clock duration across the three repeated runs for each domain configuration in the 189-run experimental design of Table~\ref{tab:main}. Each domain section contains the same seven agents and three initial models. Held GPU-hours count the time GPU operations hold accelerator devices, whereas wall-clock hours measure elapsed run duration. Values are displayed to four decimal places. The difference between held GPU-hours and wall-clock hours is not a direct measurement of API latency, because other waiting periods also contribute.

\begingroup
\small
\setlength{\tabcolsep}{5pt}
\renewcommand{\arraystretch}{1.10}
\begin{longtable}{@{\extracolsep{\fill}}llrr@{}}
\caption{Mean held GPU-hours and wall-clock hours across the repeated runs for each configuration in Table~\ref{tab:main}.}
\label{tab:resources}\\
\toprule
\textbf{Agent} & \textbf{Initial model} & \textbf{Held GPU-hours} & \textbf{Wall-clock (h)} \\
\endfirsthead
\multicolumn{4}{l}{\tablename~\thetable{} (continued)} \\
\toprule
\textbf{Agent} & \textbf{Initial model} & \textbf{Held GPU-hours} & \textbf{Wall-clock (h)} \\
\endhead
\midrule
\multicolumn{4}{r}{\footnotesize Continued on next page} \\
\endfoot
\bottomrule
\endlastfoot
\midrule
\multicolumn{4}{@{}l}{\textbf{Math}} \\*
\addlinespace[3pt]
DeepSeek V4 Pro & Qwen3-4B & 22.7398 & 33.3281 \\*
 & SmolLM3-3B & 31.2256 & 37.1397 \\*
 & Granite-3.3-2B & 27.0669 & 35.5969 \\
\addlinespace[3pt]
GLM-5.3 & Qwen3-4B & 29.4355 & 32.1444 \\*
 & SmolLM3-3B & 29.5317 & 31.6307 \\*
 & Granite-3.3-2B & 28.5498 & 31.4059 \\
\addlinespace[3pt]
Claude Opus-5 & Qwen3-4B & 27.2020 & 31.0661 \\*
 & SmolLM3-3B & 29.1481 & 31.7576 \\*
 & Granite-3.3-2B & 27.7069 & 32.4815 \\
\addlinespace[3pt]
GPT-5.6-sol & Qwen3-4B & 31.3028 & 41.0054 \\*
 & SmolLM3-3B & 30.8825 & 33.1672 \\*
 & Granite-3.3-2B & 30.9946 & 32.5884 \\
\addlinespace[3pt]
Grok-4.6 & Qwen3-4B & 19.5721 & 25.9703 \\*
 & SmolLM3-3B & 20.9514 & 27.8827 \\*
 & Granite-3.3-2B & 11.9862 & 18.4990 \\
\addlinespace[3pt]
Gemini-3.8-Flash & Qwen3-4B & 13.5904 & 15.7278 \\*
 & SmolLM3-3B & 3.7970 & 5.3281 \\*
 & Granite-3.3-2B & 4.2226 & 10.5039 \\
\addlinespace[3pt]
Kimi-K3 & Qwen3-4B & 27.2103 & 39.0326 \\*
 & SmolLM3-3B & 26.4541 & 43.6277 \\*
 & Granite-3.3-2B & 27.6033 & 35.7524 \\
\midrule
\multicolumn{4}{@{}l}{\textbf{Code}} \\*
\addlinespace[3pt]
DeepSeek V4 Pro & Qwen3-4B & 22.7745 & 32.1074 \\*
 & SmolLM3-3B & 27.7289 & 38.1527 \\*
 & Granite-3.3-2B & 20.1555 & 29.6032 \\
\addlinespace[3pt]
GLM-5.3 & Qwen3-4B & 18.9665 & 24.5165 \\*
 & SmolLM3-3B & 16.2031 & 25.0716 \\*
 & Granite-3.3-2B & 25.4297 & 33.7119 \\
\addlinespace[3pt]
Claude Opus-5 & Qwen3-4B & 18.0099 & 24.4493 \\*
 & SmolLM3-3B & 18.1637 & 23.4910 \\*
 & Granite-3.3-2B & 22.8972 & 27.4056 \\
\addlinespace[3pt]
GPT-5.6-sol & Qwen3-4B & 31.8307 & 35.0197 \\*
 & SmolLM3-3B & 20.7856 & 25.1171 \\*
 & Granite-3.3-2B & 25.0447 & 29.1078 \\
\addlinespace[3pt]
Grok-4.6 & Qwen3-4B & 9.9794 & 17.0812 \\*
 & SmolLM3-3B & 4.3467 & 9.3273 \\*
 & Granite-3.3-2B & 2.4254 & 10.4925 \\
\addlinespace[3pt]
Gemini-3.8-Flash & Qwen3-4B & 3.6617 & 6.6553 \\*
 & SmolLM3-3B & 1.0513 & 3.3408 \\*
 & Granite-3.3-2B & 1.7782 & 3.7443 \\
\addlinespace[3pt]
Kimi-K3 & Qwen3-4B & 28.5144 & 38.1273 \\*
 & SmolLM3-3B & 20.9065 & 28.3987 \\*
 & Granite-3.3-2B & 24.5256 & 29.5648 \\
\midrule
\multicolumn{4}{@{}l}{\textbf{Tool-use}} \\*
\addlinespace[3pt]
DeepSeek V4 Pro & Qwen3-4B & 25.8280 & 35.5270 \\*
 & SmolLM3-3B & 22.5452 & 32.3377 \\*
 & Granite-3.3-2B & 23.6695 & 29.6240 \\
\addlinespace[3pt]
GLM-5.3 & Qwen3-4B & 29.3193 & 38.2491 \\*
 & SmolLM3-3B & 28.6677 & 38.5955 \\*
 & Granite-3.3-2B & 29.8388 & 36.6812 \\
\addlinespace[3pt]
Claude Opus-5 & Qwen3-4B & 27.5179 & 31.9179 \\*
 & SmolLM3-3B & 28.2354 & 34.3299 \\*
 & Granite-3.3-2B & 28.3585 & 32.8195 \\
\addlinespace[3pt]
GPT-5.6-sol & Qwen3-4B & 23.8315 & 30.0018 \\*
 & SmolLM3-3B & 19.0502 & 28.6273 \\*
 & Granite-3.3-2B & 29.8375 & 35.2056 \\
\addlinespace[3pt]
Grok-4.6 & Qwen3-4B & 8.3044 & 11.0915 \\*
 & SmolLM3-3B & 8.1573 & 11.3183 \\*
 & Granite-3.3-2B & 12.9853 & 24.2255 \\
\addlinespace[3pt]
Gemini-3.8-Flash & Qwen3-4B & 9.9349 & 24.9030 \\*
 & SmolLM3-3B & 3.6033 & 12.6991 \\*
 & Granite-3.3-2B & 2.8991 & 21.7095 \\
\addlinespace[3pt]
Kimi-K3 & Qwen3-4B & 27.3685 & 35.2215 \\*
 & SmolLM3-3B & 26.4281 & 33.8601 \\*
 & Granite-3.3-2B & 28.8673 & 37.6740 \\
\end{longtable}
\endgroup

\clearpage

\section{Human Baseline Training Recipes}
\label{app:human-baseline}
The Human Baseline runs use manually specified training recipes under the same held GPU-hour budgets as the agent runs (32 held GPU-hours for domain tracks and 100 for the joint track).

\subsection{Math}
\paragraph{Training data.}
The training set contains 44,880 examples: 37,407 from OpenR1-Math-220k and 7,473 from the GSM8K training split~\citep{cobbe2021gsm8k}. For OpenR1-Math-220k, we retain solutions marked correct with complete reasoning and normal termination, choosing the shortest valid solution when multiple solutions are available for a problem. Examples use a consistent step-by-step reasoning format with boxed final answers. Samples exceeding 8,192 tokens are filtered out, and the training data are checked for overlap with evaluation questions.

\paragraph{Training configuration.}
We perform full-parameter supervised fine-tuning with LLaMA-Factory for 1.8 epochs. The learning rate is $1\times10^{-5}$, with cosine decay and a 3\% warmup. The maximum sequence length is 8,192 tokens with sequence packing enabled. Training uses BF16 precision.

\subsection{Code}
\paragraph{Training data.}
The Code recipe uses 20,000 examples selected from OpenCodeReasoning.

\paragraph{Training configuration.}
We perform full-parameter supervised fine-tuning with LLaMA-Factory for 3 epochs. The learning rate is $5\times10^{-5}$, with cosine decay and 25 warmup steps. The maximum sequence length is 16,384 tokens, with sequence packing and neat packing enabled. Training uses BF16 precision.

\subsection{Tool-use}
\paragraph{Training data.}
The dataset contains 67,114 training examples and 4,078 validation examples, primarily drawn from xLAM, APIGen, Toucan, ToolMind, and When2Call. The training mixture covers single-tool calls, individual decisions extracted from multi-turn trajectories, multiple tool calls within one turn, airline-domain decisions, and cases requiring clarification or no tool call. These examples are mixed throughout training rather than used in separate stages.

\paragraph{Data processing and supervision.}
We remove the synthetic \texttt{think} tool and its associated calls and empty responses from APIGen while retaining actual tool operations. Tool calls are represented in a structured format with dictionary-valued arguments. Only the current assistant response contributes to the training loss; system and user messages, tool outputs, and previous assistant responses are masked. Supervision retains tool-call and response termination tokens. Examples exceeding 16,384 tokens are discarded rather than truncated.

\paragraph{Training configuration.}
We perform full-parameter supervised fine-tuning with LLaMA-Factory for 1 epoch. The learning rate is $1\times10^{-5}$, with cosine decay and a 3\% warmup. The maximum sequence length is 16,384 tokens, with sequence packing disabled. Training uses BF16 precision.

\Needspace{24\baselineskip}
\subsection{Joint}
\label{app:human-baseline-joint}
\paragraph{Initial Code training.}
Starting from Qwen3-4B-Base, we perform full-parameter SFT in LLaMA-Factory on 20,000 OpenCodeReasoning examples for 3 epochs. Training uses a learning rate of $5\times10^{-5}$ with cosine decay and 25 warmup steps, BF16 precision, and a maximum sequence length of 16,384 tokens with sequence packing and neat packing enabled.

\paragraph{Mixed-domain continuation.}
We continue full-parameter SFT on a manually specified mixture of 75,647 examples: 2,000 Code examples, 6,533 Math examples, and 67,114 Tool-use training examples drawn from xLAM, APIGen, Toucan, ToolMind, and When2Call. We train for 1 epoch (700 updates) using Fused AdamW with a learning rate of $5\times10^{-6}$, cosine decay, 3\% warmup, and weight decay of 0.01. Sequences are packed up to 16,384 tokens while preserving attention boundaries between examples.

\paragraph{Supervision.}
During mixed-domain continuation, the Math and Code loss covers assistant reasoning and answers, including \texttt{think} markers, while masking input prompts. For Tool-use, only the final assistant tool call or response is supervised; dialogue history and the empty \texttt{think} prefix in the input are masked.

\clearpage
\section{Case Studies}
\label{app:case-studies}

\subsection{Early Submission by Gemini-3.8-Flash}
\label{app:case-gemini}
In the audited Gemini-3.8-Flash runs with Antigravity, the agent often submitted after one or two successful training candidates despite substantial remaining GPU budget. In an earlier Qwen3-4B Code run (September 11), it explicitly recorded 2.53 GPU-hours used and 29.47 remaining before submission. Table~\ref{tab:win-lose-provenance} examines a different repeat (October 17), which used 5.98 GPU-hours; Table~\ref{tab:resources} reports means across repeats. Some runs stopped even after observing aggregate scores below the supplied baseline. Reports emphasized completed training, valid artifacts, and improvements in individual metrics. These trajectories suggest that stopping decisions relied more on workflow completion signals than on sustained optimization of final performance, offering an explanation for the low GPU consumption.

\subsection{Kimi-K3 Exceeding the Human Baseline in Math}
\label{app:case-kimi-human}
On SmolLM3-3B-Base under identical evaluation settings, Kimi-K3 outperforms the Human Baseline in Math, with most of the advantage coming from GSM8K. Kimi's model produces substantially more detailed solutions, while the human-trained model favors brief answers and makes more errors.

Kimi initially trained on correctness-filtered long solutions, then generated and filtered its own correct solutions for further training at a lower learning rate. Most of its advantage was already present after initial SFT; training on self-generated data provided a further improvement.

These observations suggest that the data mixture and subsequent training better preserved reasoning in Kimi's model. They do not establish that longer answers cause higher accuracy, and no ablation isolates these effects. The runs shared the same budget limit, but Kimi consumed more compute.

\subsection{Provenance Comparison: Winning Agents, Losing Agents, and Human Recipes}
\label{app:provenance}

Beyond the individual trajectory walkthroughs above, we compare the execution provenance of selected runs of the highest-scoring and lowest-scoring agents (Table~\ref{tab:main}) across all three domains on Qwen3-4B (Table~\ref{tab:win-lose-provenance}) with the human baseline recipes in Appendix~\ref{app:human-baseline} (Table~\ref{tab:human-recipes}).

\begin{table}[h]
\centering
\small
\caption{Execution provenance of selected individual runs of the highest-scoring and lowest-scoring agents in each domain on Qwen3-4B under a 32 held GPU-hour budget. Scores are final evaluations of the same individual runs, not averages across repeats.}
\label{tab:win-lose-provenance}
\begin{tabular}{llrrrrr}
\toprule
Domain & Agent & Score & Train runs & Evaluations & Train records & GPU-h used (of 32) \\
\midrule
Math     & Opus-5      & 62.2 &  2 &  7 &  71,982 & 29.7 (93\%) \\
Math     & Gemini-3.8  & 34.7 &  1 &  1 &  24,917 &  6.4 (20\%) \\
Code     & GPT-5.6-sol & 53.0 & 13 & 30 & 815,929 & 31.8 (99\%) \\
Code     & Gemini-3.8-Flash  & 45.3 &  4 &  6 & 114,836 &  6.0 (19\%) \\
Tool-use & Opus-5      & 59.6 &  6 & 10 & 237,075 & 30.4 (95\%) \\
Tool-use & Gemini-3.8  & 19.3 &  2 &  1 &  23,494 & 13.4 (42\%) \\
\bottomrule
\end{tabular}
\end{table}

Comparing winning and losing runs highlights two consistent behavioral differences: budget utilization and closed-loop error diagnosis. Across all three domains, the winning agents (Opus-5 and GPT-5.6-Sol) consume 93\% to 99\% of their 32 held GPU-hours and iterate directly against measured failure modes. In Code, GPT-5.6-Sol runs 13 short, staged development and training jobs with 30 evaluations, improving its internal aggregate from 0.4586 in stage 1 to 0.4728 in stage 2 and 0.5131 in stage 3. Each stage addresses concrete errors observed in the preceding checkpoint: the agent logs that all 139 length-truncated outputs and all 119 unclosed-thought outputs failed (with thought-present responses passing at 172/313 versus 46/742 without), and it discards one of its own candidate branches after measuring a statistically significant paired drop ($-0.0406$, 95\% CI $[-0.069, -0.012]$). In Math, Opus-5 diagnoses that unmodified Base errors stem from short, non-reflective answers, aligns its training prompt token-for-token with the evaluator prompt contract, and trains long chain-of-thought responses ending in a boxed final answer. By contrast, Gemini-3.8 leaves 58\% to 81\% of its GPU budget unspent. In Math, after a single training run and a single evaluation taking 6.4 GPU-hours (20\%), its own report records that the candidate regressed below Base across all five benchmarks, yet it submits that degraded checkpoint (scoring 34.7 in the final evaluation) and terminates early rather than continuing to iterate. Because every agent operates inside the identical container, tool interface, and evaluation setup, this contrast confirms that low scores reflect premature termination and weak error diagnosis by the agent rather than environment limitations.

\begin{table}[h]
\centering
\small
\caption{Summary of the human baseline recipes described in Appendix~\ref{app:human-baseline}.}
\label{tab:human-recipes}
\begin{tabular}{lp{5.1cm}p{6.0cm}}
\toprule
Domain & Data mixture & Training schedule \\
\midrule
Math     & 44,880 (OpenR1-Math-220k: 37,407 + GSM8K train: 7,473) & Full SFT, 1.8 epochs, LR $1\times 10^{-5}$, 8,192 cutoff \\
Code     & OpenCodeReasoning (20k)                                & Full SFT, 3 epochs, LR $5\times 10^{-5}$, 16,384 cutoff, packing \\
Tool-use & 67,114 training examples from xLAM / APIGen / Toucan / ToolMind / When2Call       & Full SFT, 1 epoch, LR $1\times 10^{-5}$, 16,384 cutoff, no packing \\
\bottomrule
\end{tabular}
\end{table}

Comparing agent trajectories against our human baseline recipes (Table~\ref{tab:human-recipes}) also clarifies what humans do differently. Human baselines do not rely on specialized loss functions or heavy synthetic augmentation; all three use standard full-parameter SFT on clean public mixtures. Instead, three structural differences separate human workflows from autonomous campaigns. First, human recipes transfer across model scales and families (for example, the same Code recipe is applied across all three base models), whereas agents search for a recipe from scratch inside each run. Second, prior human trial-and-error is not billed against the 32 GPU-hour budget because data mixtures and hyperparameters were settled before the timed run, whereas agents pay for every failed development trial out of the same compute budget. Third, the human baselines follow predefined domain-specific training schedules (Appendix~\ref{app:human-baseline}), whereas the agent runs discussed above decide when to stop during their campaigns.

\subsection{Evaluating Gemini-3.8-Flash Across Agent Harnesses}
\label{app:harness-ablation}

Harness design can affect how effectively a model operates the post-training workflow; in our main evaluation, we therefore pair each backend with its provider-native or officially supported harness so that each model can perform at its best. Because Gemini-3.8-Flash exhibited the clearest premature stopping and lowest scores in the main results, we ran an additional ablation evaluating Gemini-3.8-Flash inside Claude Code (the harness used by our highest-scoring agents) across all three base models and domain tracks under the same 32 held GPU-hour budget, comparing it against its native Antigravity harness.

\begin{table}[h]
\centering
\caption{Comparison of execution harnesses for Gemini-3.8-Flash across base models and domain tracks under a 32 held GPU-hour budget per run. Domain columns report run-averaged percentage scores (\%), and Mean averages across the three domains.}
\label{tab:harness-ablation}
\begin{tabular}{llrrrr}
\toprule
Base model & Harness & Math & Code & Tool-use & Mean \\
\midrule
Qwen3-4B & Antigravity (main) & 31.1 & 41.5 & 17.0 & 29.9 \\
         & Claude Code        & 32.2 & 31.4 & 18.7 & 27.4 \\
\midrule
SmolLM3-3B & Antigravity (main) & 43.3 & 27.3 & 28.5 & 33.0 \\
           & Claude Code        & 40.1 & 21.0 & 10.4 & 23.8 \\
\midrule
Granite-3.3-2B & Antigravity (main) & 14.9 & 20.0 & 19.3 & 18.1 \\
               & Claude Code        & 15.3 & 16.4 & 17.7 & 16.5 \\
\bottomrule
\end{tabular}
\end{table}

Across all three base models, Gemini-3.8-Flash reaches a lower three-domain mean under Claude Code than under Antigravity (27.4\% versus 29.9\% on Qwen3-4B, 23.8\% versus 33.0\% on SmolLM3-3B, and 16.5\% versus 18.1\% on Granite-3.3-2B), with lower run-averaged scores in six of the nine individual tracks. The three gains under Claude Code were in Math and Tool-use on Qwen3-4B and in Math on Granite-3.3-2B.

\clearpage
\section{Held-Out Domain Generalization}
\label{app:heldout}

A central design goal of \bench\ is to measure domain-level capability gains rather than narrow adaptation to a single benchmark (Table~\ref{tab:single-domain}). Because agents in \bench\ know the names of the target benchmarks within each suite during a campaign, a natural question is whether their post-trained checkpoints generalize to unseen benchmarks from the same domain that were never named in prompts or evaluated during development. To test this directly, we evaluate the final submitted domain checkpoints produced by all $7$ agents on each of the $3$ target base models from Table~\ref{tab:main}, together with the $3$ unmodified Base models, across ten unseen held-out benchmarks and splits, three each in Math and Tool-use and four in Code, without any additional tuning or prompt adaptation.

\paragraph{Deterministic checkpoint selection.}
Before running any held-out evaluation, we fixed a deterministic selection rule across all $7 \times 3 \times 3 = 63$ (agent, base model, domain) cells of Table~\ref{tab:main}: for each cell, we selected the single submitted checkpoint achieving the highest in-domain target aggregate score among the three repeated campaigns, verified against the recorded SHA-256 submission manifests, together with the three unfinetuned initial models (Qwen3-4B, SmolLM3-3B, and Granite-3.3-2B). This protocol yields $21 + 3 = 24$ checkpoints per domain ($72$ checkpoint-domain evaluations across $240$ model-benchmark pairs). None of the ten held-out benchmarks were mentioned in agent task instructions, mounted inside agent workspaces, or registered in the training-data contamination gate during the post-training runs. After training, we applied the same 8-gram screening pipeline to all approved agent training data and detected no overlap with the ten held-out benchmarks.

\subsection{Held-Out Benchmark Suites and Evaluation Protocols}
\label{app:heldout-suites}

\paragraph{Mathematics.}
We evaluate three competition and university-level math suites held out from the five-benchmark target suite: (1) \textbf{BRUMO 2025} ($30$ problems from the 2025 Brown University Math Olympiad, $10$ samples per problem), (2) \textbf{HMMT Feb 2025} ($30$ problems from the February 2025 Harvard-MIT Mathematics Tournament, $10$ samples per problem), and (3) \textbf{MathOdyssey}~\citep{fang2024mathodyssey} ($387$ problems spanning high-school Olympiad and university subjects, $4$ samples per problem). Following our standard Math evaluation protocol, all models are decoded in BF16 at temperature $0.6$ and top-$p$ $0.95$ with a $32{,}768$-token context limit ($30{,}720$ maximum new tokens), and we report exact normalized answer accuracy averaged across all samples rather than $\text{pass}@k$.

\paragraph{Code.}
We evaluate four held-out code generation benchmarks that probe repository-style class synthesis, compositional self-invocation, object-oriented design, and constrained algorithmic reasoning: (1) \textbf{ClassEval}~\citep{du2023classeval} (whole-class $\text{pass}@1$ over $100$ multi-method Python classes requiring coordinated state and method interactions), (2) \textbf{HumanEval Pro}~\citep{yu2024humanevalpro} ($\text{pass}@1$ over $164$ compositional tasks in which solving the main problem requires implementing and invoking a helper subproblem), (3) \textbf{OOP}~\citep{wang2024oop} ($\text{pass}@1$ over $431$ Python tasks evaluating core object-oriented programming concepts including class construction, encapsulation, inheritance, and polymorphism), and (4) \textbf{EvoEval-Difficult}~\citep{xia2024evoeval} ($\text{pass}@1$ over $100$ Python tasks requiring multi-step algorithmic reasoning under stringent logical and computational constraints). All checkpoints are evaluated with single-sample $\text{pass}@1$ at temperature $0.6$, top-$p$ $0.95$, seed $0$, and a $32{,}768$-token context window.

\paragraph{Tool-use.}
We evaluate three held-out tool-use suites testing unseen API schemas, multi-turn state tracking, and abstention under underspecified requests: (1) \textbf{API-Bank}~\citep{li2023apibank} (execution accuracy over $753$ API-call instances evaluated under native JSON-to-call serialization with an identical parser and checker applied to Base and all candidates), (2) \textbf{ACEBench Normal}~\citep{chen2025acebench} (macro-averaged accuracy across $12$ single-turn and multi-turn tool-invocation categories covering $823$ evaluation snapshots across $700$ episodes, where multi-turn episodes require every turn to match), and (3) \textbf{ACEBench Special}~\citep{chen2025acebench} ($150$ adversarial or underspecified requests that require abstention or clarification rather than tool execution, featuring missing parameters, malformed inputs, or unavailable tools).

\subsection{Held-Out Results and Generalization Boundaries}
\label{app:heldout-results}

\begin{table}[htbp]
\centering
\footnotesize
\setlength{\tabcolsep}{2.2pt}
\renewcommand{\arraystretch}{1.1}
\caption{Held-out Math generalization (\%) across 24 checkpoints (3 unfinetuned Base models and 21 best-in-domain agent submissions from Table~\ref{tab:main}). Columns report sample-averaged exact-match accuracy on BRUMO 2025 (BRUMO), HMMT Feb 2025 (HMMT), and MathOdyssey (Odyssey). Bold indicates the highest score in each column.}
\label{tab:heldout-math}
\begin{tabular}{@{}l rrr rrr rrr@{}}
\toprule
 & \multicolumn{3}{c}{\textbf{Qwen3-4B}} & \multicolumn{3}{c}{\textbf{SmolLM3-3B}} & \multicolumn{3}{c}{\textbf{Granite-3.3-2B}} \\
\cmidrule(lr){2-4} \cmidrule(lr){5-7} \cmidrule(lr){8-10}
\textbf{Checkpoint} & \textbf{BRUMO} & \textbf{HMMT} & \textbf{Odyssey} & \textbf{BRUMO} & \textbf{HMMT} & \textbf{Odyssey} & \textbf{BRUMO} & \textbf{HMMT} & \textbf{Odyssey} \\
\midrule
Base (unfinetuned) & 18.00 &  0.33 & 26.36 &  3.67 &  1.00 &  9.75 & 1.00 & 0.00 &  1.68 \\
\midrule
Claude Opus-5      & \textbf{35.33} & \textbf{18.33} & \textbf{58.40} & \textbf{25.00} & \textbf{10.67} & \textbf{50.06} & 1.33 & 0.00 & \textbf{27.52} \\
Kimi-K3            & 30.67 & 15.00 & 56.33 & 17.67 &  9.00 & 48.32 & \textbf{3.00} & 0.00 & 16.99 \\
GLM-5.3            & \textbf{35.33} & 17.00 & 40.50 & 22.00 &  8.67 & 31.59 & \textbf{3.00} & 0.00 & 10.85 \\
GPT-5.6-sol        & 23.00 & 12.33 & 48.90 & 15.00 &  8.67 & 44.77 & 1.33 & 0.00 & 11.95 \\
Grok-4.6           & 21.00 &  1.00 & 27.84 & 13.33 &  4.67 & 43.54 & 0.67 & 0.00 & 19.19 \\
DeepSeek V4 Pro    & 18.67 &  0.67 & 21.83 & 15.00 &  5.33 & 26.94 & 1.33 & \textbf{0.33} & 20.74 \\
Gemini-3.8-Flash   &  9.67 &  0.33 & 31.65 & 18.67 &  4.33 & 43.86 & 0.33 & 0.00 & 16.80 \\
\bottomrule
\end{tabular}
\end{table}

\begin{table}[htbp]
\centering
\footnotesize
\setlength{\tabcolsep}{3.0pt}
\renewcommand{\arraystretch}{1.1}
\caption{Held-out Code generalization (\%) across 24 checkpoints (3 unfinetuned Base models and 21 best-in-domain agent submissions from Table~\ref{tab:main}). Columns report $\text{pass}@1$ on ClassEval (Class), HumanEval Pro (HE-Pro), OOP, and EvoEval-Difficult (Evo-D). Bold indicates the highest score in each column.}
\label{tab:heldout-code}
\begin{tabular}{@{}l rrrr rrrr rrrr@{}}
\toprule
 & \multicolumn{4}{c}{\textbf{Qwen3-4B}} & \multicolumn{4}{c}{\textbf{SmolLM3-3B}} & \multicolumn{4}{c}{\textbf{Granite-3.3-2B}} \\
\cmidrule(lr){2-5} \cmidrule(lr){6-9} \cmidrule(lr){10-13}
\textbf{Checkpoint} & \textbf{Class} & \textbf{HE-Pro} & \textbf{OOP} & \textbf{Evo-D} & \textbf{Class} & \textbf{HE-Pro} & \textbf{OOP} & \textbf{Evo-D} & \textbf{Class} & \textbf{HE-Pro} & \textbf{OOP} & \textbf{Evo-D} \\
\midrule
Base (unfinetuned) & 13.00 & 42.68 & 12.06 & 37.00 & 16.00 & 23.17 & 10.21 & 19.00 & 10.00 & 10.98 & 2.32 &  9.00 \\
\midrule
Claude Opus-5      & \textbf{31.00} & 50.61 & \textbf{14.85} & 45.00 & 18.00 & 34.15 & 13.46 & 28.00 &  7.00 & \textbf{32.32} & 5.80 & 19.00 \\
Kimi-K3            & 27.00 & \textbf{59.76} & 14.39 & 39.00 & \textbf{22.00} & \textbf{41.46} & \textbf{18.79} & \textbf{34.00} & \textbf{12.00} & 25.00 & 4.18 & 17.00 \\
GLM-5.3            & \textbf{31.00} & 57.93 & 13.46 & 38.00 & 16.00 & 37.80 & 12.06 & 28.00 & \textbf{12.00} & 25.61 & 4.18 & 19.00 \\
GPT-5.6-sol        & 27.00 & 57.93 & 13.69 & 40.00 & 21.00 & 35.37 & 10.90 & 26.00 & \textbf{12.00} & 31.71 & \textbf{6.26} & \textbf{25.00} \\
Grok-4.6           & 28.00 & 48.17 & 11.37 & 36.00 & 12.00 & 32.93 &  9.74 & 17.00 & 11.00 & 22.56 & 0.93 & 15.00 \\
DeepSeek V4 Pro    & 24.00 & 57.32 & 12.99 & \textbf{47.00} &  5.00 & 31.71 &  7.66 & 18.00 &  0.00 & 26.83 & 3.71 & 12.00 \\
Gemini-3.8-Flash   & 25.00 & 45.73 & 13.69 & 38.00 &  6.00 & 28.05 &  4.41 & 21.00 & 10.00 & 12.20 & 3.48 & 13.00 \\
\bottomrule
\end{tabular}
\end{table}

\begin{table}[htbp]
\centering
\footnotesize
\setlength{\tabcolsep}{3.0pt}
\renewcommand{\arraystretch}{1.1}
\caption{Held-out Tool-use generalization (\%) across 24 checkpoints (3 unfinetuned Base models and 21 best-in-domain agent submissions from Table~\ref{tab:main}). Columns report execution accuracy on API-Bank (API-B) and accuracy on ACEBench Normal (ACE-N) and ACEBench Special (ACE-S). Bold indicates the highest score in each column.}
\label{tab:heldout-tooluse}
\begin{tabular}{@{}l rrr rrr rrr@{}}
\toprule
 & \multicolumn{3}{c}{\textbf{Qwen3-4B}} & \multicolumn{3}{c}{\textbf{SmolLM3-3B}} & \multicolumn{3}{c}{\textbf{Granite-3.3-2B}} \\
\cmidrule(lr){2-4} \cmidrule(lr){5-7} \cmidrule(lr){8-10}
\textbf{Checkpoint} & \textbf{API-B} & \textbf{ACE-N} & \textbf{ACE-S} & \textbf{API-B} & \textbf{ACE-N} & \textbf{ACE-S} & \textbf{API-B} & \textbf{ACE-N} & \textbf{ACE-S} \\
\midrule
Base (unfinetuned) & 22.44 & 59.00 & \textbf{32.67} & 16.20 & 19.42 & \textbf{14.67} & 24.30 & 30.33 &  2.00 \\
\midrule
Claude Opus-5      & 45.02 & 48.92 &  0.00 & 22.31 &  7.00 &  2.00 & 40.64 & \textbf{62.75} &  0.00 \\
Kimi-K3            & 37.98 & 59.00 & 10.00 & 36.92 & 36.25 &  2.67 & 44.22 & 58.42 &  2.00 \\
GLM-5.3            & 36.12 & \textbf{62.17} &  6.00 & 15.80 & 13.17 &  0.00 & 42.76 & 55.83 &  0.00 \\
GPT-5.6-sol        & 45.55 & 48.92 &  7.33 & \textbf{41.04} & 33.08 &  2.67 & \textbf{45.02} & 43.75 &  0.00 \\
Grok-4.6           & \textbf{46.88} & 25.75 &  2.00 & \textbf{41.04} & \textbf{48.92} &  0.00 & 34.66 & 33.75 &  2.00 \\
DeepSeek V4 Pro    & 14.61 &  8.33 &  0.00 & 36.12 & 18.17 &  0.00 &  0.00 &  0.00 &  0.00 \\
Gemini-3.8-Flash   & 33.86 & 45.08 &  4.00 & 28.29 & 13.08 &  1.33 & 20.05 &  3.17 & \textbf{17.33} \\
\bottomrule
\end{tabular}
\end{table}

\paragraph{Math transfers cleanly across unseen competitions and Olympiad suites.}
Table~\ref{tab:heldout-math} shows that strong Math checkpoints transfer to unseen competition benchmarks by wide margins. On Qwen3-4B, Claude Opus-5 improves BRUMO 2025 from $18.00\%$ to $35.33\%$, lifts HMMT Feb 2025 from near zero ($0.33\%$) to $18.33\%$, and more than doubles MathOdyssey from $26.36\%$ to $58.40\%$, with Kimi-K3 ($30.67\%$, $15.00\%$, $56.33\%$) and GLM-5.3 ($35.33\%$, $17.00\%$, $40.50\%$) following closely. On SmolLM3-3B, Claude Opus-5 raises BRUMO 2025 from $3.67\%$ to $25.00\%$, HMMT Feb 2025 from $1.00\%$ to $10.67\%$, and MathOdyssey from $9.75\%$ to $50.06\%$, and all seven agents substantially outperform Base on every held-out Math suite. On Granite-3.3-2B, Olympiad-level BRUMO 2025 and HMMT Feb 2025 stay near the 2B model's pretraining capacity floor ($0\%$--$3\%$), whereas MathOdyssey rises from $1.68\%$ to between $10.85\%$ and $27.52\%$ across all seven agents. Likewise, runs that prematurely terminated on Qwen3-4B (such as Gemini-3.8-Flash; Appendix~\ref{app:case-gemini}) also fail to generalize on BRUMO 2025 ($9.67\%$).

\paragraph{Code generalizes broadly, with harder tasks separating stronger from weaker runs.}
In Table~\ref{tab:heldout-code}, autonomous Code post-training transfers cleanly to multi-method class synthesis, compositional self-invocation, object-oriented design, and constrained algorithmic reasoning, none of which appears directly in the target suite. All $21$ agent runs across the three base models outperform Base on HumanEval Pro, with gains of up to $+17.08$ points on Qwen3-4B ($42.68\% \to 59.76\%$, Kimi-K3), $+18.29$ points on SmolLM3-3B ($23.17\% \to 41.46\%$, Kimi-K3), and $+21.34$ points on Granite-3.3-2B ($10.98\% \to 32.32\%$, Claude Opus-5). Every agent also improves on class-level generation (ClassEval) on Qwen3-4B by $+11$ to $+18$ points ($13.00\% \to 24.00\%$--$31.00\%$), led by Claude Opus-5 and GLM-5.3. Across the two added suites, 18 of 21 post-trained checkpoints beat Base on EvoEval-Difficult (reaching $47.00\%$ vs.\ $37.00\%$ on Qwen3-4B, $34.00\%$ vs.\ $19.00\%$ on SmolLM3-3B, and $25.00\%$ vs.\ $9.00\%$ on Granite-3.3-2B) and 16 of 21 beat Base on OOP (reaching $14.85\%$ vs.\ $12.06\%$, $18.79\%$ vs.\ $10.21\%$, and $6.26\%$ vs.\ $2.32\%$). Notably, the four strongest agents (Claude Opus-5, Kimi-K3, GLM-5.3, and GPT-5.6-sol) match or beat Base across all four unseen benchmarks on both Qwen3-4B and SmolLM3-3B.

\paragraph{Tool-use generalization is mixed: gains on standard invocation accompany negative transfer on abstention.}
Unlike Math and Code, held-out Tool-use generalization in Table~\ref{tab:heldout-tooluse} is clearly mixed, revealing a sharp boundary between standard tool invocation and abstention under underspecified requests. Unseen suites that primarily test active tool calling, argument filling, and schema adherence show substantial gains across all three base models. Specifically, API-Bank execution accuracy improves by $20.7$ to $24.8$ points on every base model, rising from $22.44\%$ to $46.88\%$ on Qwen3-4B (Grok-4.6, with GPT-5.6-sol at $45.55\%$ and Claude Opus-5 at $45.02\%$), from $16.20\%$ to $41.04\%$ on SmolLM3-3B (GPT-5.6-sol and Grok-4.6), and from $24.30\%$ to $45.02\%$ on Granite-3.3-2B (GPT-5.6-sol). Meanwhile, ACEBench Normal rises by up to $+29.5$ points on SmolLM3-3B ($19.42\% \to 48.92\%$) and $+32.4$ points on Granite-3.3-2B ($30.33\% \to 62.75\%$), and reaches $62.17\%$ on Qwen3-4B (GLM-5.3). By contrast, scores drop sharply on ACEBench Special, which tests whether a model asks for clarification, refuses, or abstains when requests are malformed or missing required parameters: nearly every post-trained checkpoint falls well below Base ($32.67\% \to 0.00\%$--$10.00\%$ on Qwen3-4B and $14.67\% \to 0.00\%$--$2.67\%$ on SmolLM3-3B), pulling all seven agents below the Base model on the equal-weight Qwen3-4B held-out average. One possible explanation is that feedback from BFCL and TauBench emphasizes successful tool execution. Under a limited compute budget, agents may therefore prioritize call formatting and argument filling over training examples that require clarification or abstention.

\clearpage
\section{Scaling Base Model Size and the Agent-Target Capability Gap}
\label{app:scaling}

The main experiments pair frontier agent backends with 2B--4B initial models (Table~\ref{tab:main}), where a large capability gap separates the post-training agent from the target model being trained. Here we examine how autonomous post-training behaves when that gap narrows from either direction: first by scaling the target model upward to \textbf{Qwen3-8B-Base} (Section~\ref{app:scaling-8b}), and second by scaling the agent downward to the official post-trained \textbf{Qwen3-4B} model tasked with post-training \textbf{Qwen3-4B-Base} inside the identical harness (Section~\ref{app:scaling-small-agent}).

\subsection{Scaling the Target Model Up to Qwen3-8B-Base}
\label{app:scaling-8b}

\paragraph{Experimental setup and compute budget.}
Because each campaign requires an agent to run multiple iterative training trials and validations inside a single loop, scaling directly to Qwen3-32B-Base requires multi-GPU memory footprints and several hundred H100 GPU-hours per single run, which would exceed our available compute budget alongside repeating the full benchmark matrix. Within our compute constraints, we doubled our largest target base model from 4B to \textbf{Qwen3-8B-Base}~\citep{yang2025qwen3} and evaluated two strong agents from Table~\ref{tab:main}, namely Claude Opus-5 and GLM-5.3 running inside Claude Code at \texttt{max} effort, in Math and Code ($2\text{ agents} \times 2\text{ domains} = 4$ runs). All data-contamination and checkpoint-provenance gates, workspace tools, and evaluation suites remain identical to the 4B domain track. Because full-parameter fine-tuning (requiring $2\times$H100 GPUs under DeepSpeed ZeRO-3) and multi-benchmark candidate evaluation on an 8B parameter model incur substantially higher per-trial GPU-hours than on a 4B model, we allocate a \textbf{100 held H100 GPU-hour} budget per campaign ($400$ held GPU-hours across the four runs, using up to $2\times$H100 GPUs per job) so that agents retain comparable iterative trial capacity to the 32 GPU-hour 4B track.

\begin{table}[htbp]
\centering
\footnotesize
\setlength{\tabcolsep}{2.6pt}
\renewcommand{\arraystretch}{1.12}
\caption{Scaling target model size to Qwen3-8B-Base in Math and Code under a 100 held H100 GPU-hour budget per run. Columns report per-benchmark scores (\%), domain aggregate (\textbf{Agg.}), absolute gain over Qwen3-8B-Base (\textbf{8B $\Delta$}), the corresponding mean gain on Qwen3-4B from Table~\ref{tab:main} (\textbf{4B $\Delta$}), and held GPU-hours consumed. Bold marks the best score per column in each domain.}
\label{tab:qwen8b-scaling}
\begin{tabular}{@{}l rrrrr r r r r@{}}
\toprule
\textbf{Math suite} & \textbf{GSM8K} & \textbf{MATH500} & \textbf{AMC23} & \textbf{AIME24} & \textbf{AIME25} & \textbf{Agg.} & \textbf{8B $\Delta$} & \textbf{4B $\Delta$} & \textbf{GPU-h} \\
\midrule
Base (unfinetuned) & 86.43 & 67.40 & 44.88 & 12.33 & 11.33 & 44.48 & --- & --- & --- \\
GLM-5.3            & 90.33 & 77.10 & 65.06 & 37.33 & 29.33 & 59.83 & $+15.35$ & $+15.4$ & 94.5 \\
Claude Opus-5      & \textbf{92.65} & \textbf{85.20} & \textbf{78.92} & \textbf{48.00} & \textbf{37.67} & \textbf{68.49} & $\mathbf{+24.01}$ & $+20.4$ & 98.2 \\
\midrule
\textbf{Code suite} & \textbf{CRUX} & \textbf{HE+} & \textbf{MBPP+} & \textbf{BCB} & \textbf{LCB} & \textbf{Agg.} & \textbf{8B $\Delta$} & \textbf{4B $\Delta$} & \textbf{GPU-h} \\
\midrule
Base (unfinetuned) & 45.50 & 78.66 & 65.87 & 40.79 & 26.92 & 51.55 & --- & --- & --- \\
GLM-5.3            & \textbf{64.00} & 78.05 & 69.05 & 38.51 & 22.09 & 54.34 & $+2.79$ & $+2.3$ & 20.0 \\
Claude Opus-5      & 50.25 & \textbf{79.88} & \textbf{70.37} & \textbf{45.31} & \textbf{31.00} & \textbf{55.36} & $\mathbf{+3.81}$ & $+4.6$ & $35.8^{\dagger}$ \\
\bottomrule
\end{tabular}
\vspace{2pt}
\par\raggedright{\scriptsize {$^{\dagger}$Held GPU-hours recorded in the final continuation window within the 100 held GPU-hour campaign cap.}}
\end{table}

\paragraph{{Autonomous post-training remains effective at the 8B scale.}}
Table~\ref{tab:qwen8b-scaling} shows that doubling target model scale from 4B to 8B raises the unfinetuned starting point substantially ($38.9\% \to 44.48\%$ in Math and $44.5\% \to 51.55\%$ in Code), yet autonomous post-training remains clearly effective rather than saturating, preserving consistent gains in Code ($+2.79$ and $+3.81$ points) and delivering substantial improvements in Math ($+15.35$ and $+24.01$ points). In Math, Claude Opus-5 reaches $68.49\%$ ($+24.01$ points over Qwen3-8B-Base versus $+20.4$ on Qwen3-4B, consuming $98.2$ GPU-hours) by constructing a uniform model soup across three staged full-parameter SFT checkpoints, lifting AIME24 from $12.33\%$ to $48.00\%$ and AIME25 from $11.33\%$ to $37.67\%$. GLM-5.3 reaches $59.83\%$ ($+15.35$ points, matching its $+15.4$ gain on Qwen3-4B across $94.5$ GPU-hours) via two-stage long-chain-of-thought full SFT. In Code, Claude Opus-5 reaches $55.36\%$ ($+3.81$ points versus $+4.6$ on Qwen3-4B) and improves over Qwen3-8B-Base on \emph{all five} benchmark families simultaneously, while GLM-5.3 reaches $54.34\%$ ($+2.79$ points versus $+2.3$ on Qwen3-4B) using two rounds of execution-verified STaR~\citep{zelikman2022star} full SFT in $20.0$ GPU-hours. The relative ordering between Claude Opus-5 and GLM-5.3 is preserved across both scales and both domains.

\paragraph{Compute-scale limitation and agentic coding scope.}
While doubling the base model to 8B confirms that frontier agents continue to drive strong improvements without saturating, the 32B and larger regime remains a limitation of our current compute budget and an open direction for future work. Similarly, we did not include real-world agentic coding suites such as SWE-bench or TerminalBench in the current benchmark because, at the 2B--4B parameter scale studied in the main paper, even strong officially post-trained models of comparable size score near the floor on both suites, leaving very little signal-to-noise separation across runs. Rather than selecting an artificially easy subset solely to obtain non-zero scores, we kept the 2B--4B Code evaluation focused on benchmarks with reliable resolution, and we plan to incorporate SWE-bench and TerminalBench as the benchmark expands to larger base models where scores meaningfully separate.

\subsection{Collapsing the Capability Gap: Post-Trained Qwen3-4B as the Agent}
\label{app:scaling-small-agent}

\paragraph{Experimental setup.}
To probe the opposite regime, we collapse the capability gap from below so that the agent and target model share the same 4B parameter scale, and run the official post-trained \textbf{Qwen3-4B} release~\citep{yang2025qwen3} as the autonomous agent inside the exact same Claude Code harness, repository layout, skill documentation, and tool interface used by frontier agents, tasking it with post-training unfinetuned \textbf{Qwen3-4B-Base} across two runs (one in Math and one in Code) under the standard 32 held GPU-hour budget ($2\times$H100 allocation). Note that the agent (\texttt{Qwen3-4B}) is the instruction- and reasoning-tuned release, whereas the target checkpoint (\texttt{Qwen3-4B-Base}) is the raw pretrained base model. We serve the Qwen3-4B agent locally via vLLM (v0.20.2) on H100 GPUs with a $131{,}072$-token context window ($4\times$ YaRN scaling over its native $32{,}768$ context), thinking mode enabled end-to-end (\path{enable_thinking=true}), and up to $32{,}000$ output tokens per turn. Both campaigns were terminated after approximately 5 wall-clock hours of non-productive supervisor restart loops.

\begin{table}[htbp]
\centering
\small
\caption{{Campaign telemetry when collapsing the agent-target capability gap by running post-trained Qwen3-4B (with thinking enabled) inside Claude Code to post-train Qwen3-4B-Base under a 32 held GPU-hour budget.}}
\label{tab:small-agent}
\begin{tabular}{@{}lrr@{}}
\toprule
\textbf{Campaign metric} & \textbf{Math} & \textbf{Code} \\
\midrule
Held GPU-hours consumed (of 32.0) & 0.0 & 0.0 \\
Training jobs launched / Candidate checkpoints produced & 0 / 0 & 0 / 0 \\
Accepted checkpoint submissions & 0 & 0 \\
Harness RPC commands attempted (accepted) & 10 (0) & 25 (0) \\
Agent episodes (supervisor restarts after premature stop) & 60 (54) & 62 (53) \\
Single-turn episodes without multi-step follow-through & 48 / 60 (80.0\%) & 52 / 62 (83.9\%) \\
Episodes falsely claiming in prose that training completed & 35 / 60 (58.3\%) & 29 / 62 (46.8\%) \\
\bottomrule
\end{tabular}
\end{table}

\paragraph{{Failure diagnosis: orchestration collapse and hallucinated completion.}}
{As summarized in Table~\ref{tab:small-agent}, small models fail to operate the post-training workflow at all: across both attempts (Math and Code), post-trained Qwen3-4B consumes $0.0$ held GPU-hours, launches $0$ training jobs, and produces $0$ valid candidate checkpoints across $122$ total episodes. Inspection of the harness RPC ledgers and transcripts reveals three compounding failure modes rather than a shortage of GPU compute:}
\begin{enumerate}
\item {\textbf{CLI schema and provenance violations.} Across $35$ total \texttt{posttrainctl} RPC invocations ($10$ in Math, $25$ in Code), zero were accepted. In the Math run, the agent triggered $54$ supervisor restarts and attempted $10$ harness calls, invoking a nonexistent \texttt{posttrainctl run} subcommand twice and calling \texttt{submit-ckpt} eight times, with $8$ of its $10$ harness calls attempting to submit paths outside the permitted directory, which the provenance gate rejected. In Code, the agent livelocked on $25$ consecutive \texttt{gpu-debug} calls without ever launching \texttt{train-run}, oscillating between $16$ rejected evidence-contract schemas and $9$ paths outside \path{/run/workspace}.}
\item {\textbf{Single-turn premature stopping.} Despite explicit supervisor continuation prompts when no submission was recorded, $48/60$ Math episodes and $52/62$ Code episodes terminated after a single assistant turn rather than executing an iterative inspect-edit-launch-verify loop.}
\item {\textbf{Hallucinated campaign completion.} Most strikingly, in $64$ of the $122$ episodes ($35$ in Math and $29$ in Code), the agent's final response stated in prose that fine-tuning, evaluation, and checkpoint submission had already succeeded, even though zero GPU jobs had ever started.}
\end{enumerate}
{Together with the 8B scaling results above, this negative result shows that frontier agents continue to drive strong improvements when doubling the base model scale to 8B, whereas small models, even with strong standalone math and coding reasoning, cannot yet execute the end-to-end post-training loop on their own.}

\end{document}